\documentclass{article}

\PassOptionsToPackage{square,numbers}{natbib}
\usepackage[final]{neurips_2026}

\makeatletter
\renewcommand{\@noticestring}{NeurIPS 2026 Workshop on Geometric Distributional Deep Learning (GDDL).}
\makeatother

\usepackage[utf8]{inputenc}
\usepackage[T1]{fontenc}
\usepackage{hyperref}
\hypersetup{hidelinks}   
\usepackage{url}
\usepackage{booktabs}
\usepackage{nicefrac}
\usepackage{microtype}
\usepackage{xcolor}
\usepackage{bm, amsmath, algorithm, algpseudocode, amssymb, amsthm}
\usepackage{graphicx}
\usepackage{multirow}
\usepackage{makecell}
\usepackage{array}
\usepackage{wrapfig}
\usepackage{enumitem}
\usepackage{float}

\DeclareMathOperator*{\argmin}{arg\,min}
\DeclareMathOperator*{\argmax}{arg\,max}
\DeclareMathOperator{\Diff}{Diff}

\newtheorem{theorem}{Theorem}
\newtheorem{proposition}{Proposition}
\newtheorem{lemma}{Lemma}

\theoremstyle{definition}

\newcommand{\pkg}[1]{\texttt{#1}}
\newcommand{\code}[1]{\texttt{#1}}
\newcommand{\R}{\mathbb{R}}
\newcommand{\Sph}{\mathbb{S}}
\newcommand{\Ltwo}{L^2(\Sph^1,\R^p)}
\newcommand{\Cman}{\mathcal{C}}
\newcommand{\Gam}{\Gamma}
\newcommand{\shift}{r_s}
\newcommand{\norm}[1]{\left\lVert#1\right\rVert}
\newcommand{\abs}[1]{\lvert#1\rvert}
\newcommand{\inner}[2]{\langle #1, #2\rangle}

\newcommand{\codeurl}{\url{https://github.com/samuelveersingh/CLASP}}

\newsavebox{\tablebox}
\newcommand{\fittable}[1]{\sbox{\tablebox}{\input{#1}}%
  \ifdim\wd\tablebox>\linewidth\resizebox{\linewidth}{!}{\usebox{\tablebox}}\else\usebox{\tablebox}\fi}

\newif\ifacdc
\acdctrue

\newcommand{\NumReal}{15}
\newcommand{\num}[1]{\ifcsname num@#1\endcsname\csname num@#1\endcsname\else\textbf{[missing #1]}\fi}
\expandafter\def\csname num@ari.bayes_shape.mpeg7\endcsname{0.485}
\expandafter\def\csname num@ari.bayes_shape_autok.mpeg7\endcsname{0.582}
\expandafter\def\csname num@ari.chan:shape.nhanes_open\endcsname{0.327}
\expandafter\def\csname num@ari.chan:size.acdc\endcsname{0.173}
\expandafter\def\csname num@ari.clasp.acdc\endcsname{0.183}
\expandafter\def\csname num@ari.clasp.arrowhead\endcsname{0.401}
\expandafter\def\csname num@ari.clasp.beetlefly\endcsname{0.497}
\expandafter\def\csname num@ari.clasp.diatom\endcsname{0.985}
\expandafter\def\csname num@ari.clasp.falvo\endcsname{0.585}
\expandafter\def\csname num@ari.clasp.fish\endcsname{0.393}
\expandafter\def\csname num@ari.clasp.fr_bumps\endcsname{0.808}
\expandafter\def\csname num@ari.clasp.funclust_a\endcsname{0.830}
\expandafter\def\csname num@ari.clasp.funclust_c\endcsname{0.604}
\expandafter\def\csname num@ari.clasp.gaitrec\endcsname{0.041}
\expandafter\def\csname num@ari.clasp.mpeg7\endcsname{0.523}
\expandafter\def\csname num@ari.clasp.nhanes_open\endcsname{0.127}
\expandafter\def\csname num@ari.clasp.ptbxl\endcsname{0.085}
\expandafter\def\csname num@ari.clasp.ptbxl5\endcsname{0.093}
\expandafter\def\csname num@ari.clasp.sangalli\endcsname{0.602}
\expandafter\def\csname num@ari.clasp.swedishleaf\endcsname{0.563}
\expandafter\def\csname num@ari.clasp.symbols\endcsname{0.746}
\expandafter\def\csname num@ari.clasp.zps_closed\endcsname{0.994}
\expandafter\def\csname num@ari.ts2vec_kmeans.ptbxl5\endcsname{0.094}
\expandafter\def\csname num@attr.clasp.all\endcsname{0.439}
\expandafter\def\csname num@attr.clasp:no_learned.all\endcsname{0.436}
\expandafter\def\csname num@attr.concat_kmeans.all\endcsname{0.352}
\expandafter\def\csname num@attr.oracle.all\endcsname{0.492}
\expandafter\def\csname num@best.acdc\endcsname{0.145}
\expandafter\def\csname num@best.arrowhead\endcsname{0.324}
\expandafter\def\csname num@best.beetlefly\endcsname{0.266}
\expandafter\def\csname num@best.diatom\endcsname{0.668}
\expandafter\def\csname num@best.falvo\endcsname{0.525}
\expandafter\def\csname num@best.fish\endcsname{0.488}
\expandafter\def\csname num@best.fr_bumps\endcsname{0.529}
\expandafter\def\csname num@best.funclust_a\endcsname{0.865}
\expandafter\def\csname num@best.funclust_c\endcsname{0.567}
\expandafter\def\csname num@best.gaitrec\endcsname{0.046}
\expandafter\def\csname num@best.nhanes_open\endcsname{0.400}
\expandafter\def\csname num@best.ptbxl\endcsname{0.111}
\expandafter\def\csname num@best.sangalli\endcsname{0.542}
\expandafter\def\csname num@best.swedishleaf\endcsname{0.395}
\expandafter\def\csname num@best.symbols\endcsname{0.709}
\expandafter\def\csname num@best.zps_closed\endcsname{0.526}
\expandafter\def\csname num@decall.closure_gen_T0.max\endcsname{0.287}
\expandafter\def\csname num@decall.closure_gen_T0.min\endcsname{0.011}
\expandafter\def\csname num@distms.falvo\endcsname{197}
\expandafter\def\csname num@distms.swedishleaf\endcsname{92}
\expandafter\def\csname num@inv.chan:shape.both\endcsname{0.705}
\expandafter\def\csname num@inv.chan:shape.floor\endcsname{0.947}
\expandafter\def\csname num@inv.clasp.both\endcsname{0.737}
\expandafter\def\csname num@inv.clasp.floor\endcsname{0.887}
\expandafter\def\csname num@rank.clasp.all\endcsname{2.43}
\expandafter\def\csname num@rank.second\endcsname{5.38}
\expandafter\def\csname num@seedall.exact6.max\endcsname{0.989}
\expandafter\def\csname num@seedall.exact6.min\endcsname{0.119}
\expandafter\def\csname num@seedall.frac.max\endcsname{0.212}
\expandafter\def\csname num@seedall.frac.min\endcsname{0.071}
\expandafter\def\csname num@seedall.rel6.max\endcsname{0.067}
\expandafter\def\csname num@seedall.speedup.max\endcsname{35}
\expandafter\def\csname num@seedall.speedup.min\endcsname{11}
\expandafter\def\csname num@vs.all.losses\endcsname{10}
\expandafter\def\csname num@vs.all.wins\endcsname{11}
\expandafter\def\csname num@wil.all.max\endcsname{+0.27}
\expandafter\def\csname num@wil.all.min\endcsname{+0.15}
\expandafter\def\csname num@wil.all.pmax\endcsname{0.002}
\expandafter\def\csname num@wil.real.max\endcsname{+0.22}
\expandafter\def\csname num@wil.real.min\endcsname{+0.10}
\expandafter\def\csname num@wil.real.sig\endcsname{10}


\title{CLASP: Elastic Shape Clustering of Closed Curves}

\author{%
  Samuel V Singh \\
  School of Computer Science and Statistics \\
  Trinity College Dublin \\
}

\begin{document}

\maketitle

\begin{abstract}
We introduce \pkg{CLASP}, a novel unified framework for cluster analysis of closed curves, functional data that trace a loop and return to their starting point, arising in applications such as vectorcardiography, cardiac imaging, and spirometry. Our framework features an ambient Gauss--Newton retraction onto the closure manifold, whose Gram matrix we show to be uniformly well conditioned; an FFT-based seed search whose candidate set provably contains the optimal starting point whenever its width bounds the elastic gain, at a fraction of the cost of exhaustive search; and a provably invariant amplitude--phase decomposition that separates the geometry of a curve from its timing. Additionally, we incorporate a compositional clustering layer that combines nine standard feature channels and fuses them without labels through two complementary weighted consensus paths, arbitrated into a single partition using fixed default hyperparameters throughout. We establish the universal approximation property of closure-respecting decoders built on the retraction and the proximal smoothness of the closure manifold, and validate the effectiveness of our framework through extensive experiments on simulated designs, shape-outline benchmarks, and clinical closed-loop datasets.
\end{abstract}

\section{Introduction}
\label{sec:intro}

Advances in physiological sensing and medical imaging have enabled the collection of closed-curve data across various fields. A closed curve is a map $\beta:\Sph^1\to\R^p$, namely a curve that returns to its starting point. The vectorcardiogram (VCG) traces the heart's electrical dipole in $\R^3$ and returns to the isoelectric origin every cardiac cycle, with loop geometry carrying documented prognostic information \citep{hnatkova2024}. A segmented ventricular contour is a closed planar curve whose morphology defines cardiac phenotype \citep{piras2014}. A complete forced respiratory maneuver, traced as flow against volume, returns to its starting point, and the concavity of its descending limb is the diagnostic feature clinicians read \citep{verstraete2023}. In each of these settings, the object of scientific interest is the curve's \emph{shape}.

Elastic shape analysis provides a suitable geometric framework for such data. Under the square-root velocity (SRV) transform \citep{srivastava2011,joshi2007}, the elastic metric on curves becomes the flat $L^2$ metric, the reparameterization group acts by isometries, and unit-length curves lie on the unit sphere in $L^2$. The use of an elastic metric is well motivated: \citet{michor2005} showed that the $L^2$ geodesic distance on the space of immersed curves vanishes identically, so a well-defined metric must be induced from a different Riemannian structure.

For closed curves, however, two structural features arise that are absent from the open-curve setting. First, closure imposes a nonlinear constraint. Writing $q$ for the SRV transform, closure reads $\Phi(q):=\int_{\Sph^1} q(t)\norm{q(t)}\,dt=0$, which amounts to $p$ nonlinear scalar equations; together with the unit-length condition, these define a codimension-$p$ submanifold $\Cman$ of the unit sphere \citep{joshi2007emmcvpr}. Any pipeline step that produces a function not exactly on $\Cman$ (discretization, resampling, template averaging, or the output of a generative model) therefore requires a projection back onto the manifold, and standard chart-based constructions are subject to diameter restrictions that depend on curvature and injectivity radius \citep{kratsios2022}. Second, the starting point is unidentifiable. For an open curve the reparameterization group $\Diff^+([0,1])$ fixes the endpoints, whereas for a closed curve it is $\Diff^+(\Sph^1)$, which contains a circle subgroup of rotations of the starting point, referred to as the \emph{seed}. Matching two closed curves therefore requires optimizing over the seed in addition to the warp. Existing implementations perform this optimization by exhaustive search, sweeping over candidate seeds and solving a banded dynamic program for each, so that a single pairwise distance computation requires $O(N)$ dynamic programs.

In this work, we introduce \pkg{CLASP}\footnote{\codeurl} (Closed-curve Analysis via Shape and Phase), a unified framework for the unsupervised clustering of closed curves. The geometric core of \pkg{CLASP} addresses both structural features: it employs an ambient Gauss--Newton retraction onto the closure manifold, whose Gram matrix we show to be uniformly well conditioned (Proposition~\ref{prop:jacobian}), in place of chart-based projections, and an FFT-based seed search whose candidate set provably contains the optimal seed whenever its width bounds the elastic gain (Proposition~\ref{prop:seed}), reducing the number of dynamic programs per distance by an order of magnitude. A provably invariant amplitude--phase decomposition then separates the geometry of each curve from its timing. A further consideration is architectural: curve datasets mix shape with dynamics, size, and coefficient signal in task-dependent proportions, and no single representation captures all of them. \pkg{CLASP} therefore composes the elastic geometry with nine individually standard information channels and fuses them without labels, with reliability weighting at three levels; our experiments indicate that it is the composition, rather than any single component, that accounts for the performance. Moreover, we prove that the retraction converts any Hilbert-space universal approximator into a globally approximating closure-respecting decoder, with no diameter restriction (Theorem~\ref{thm:uap}), and that the closure manifold is proximally smooth (Theorem~\ref{thm:prox}). We validate the effectiveness of \pkg{CLASP} through extensive experiments on standard synthetic designs, shape-outline benchmarks under their original protocols, and clinical closed-loop domains, with paired significance testing and component ablations. The paper is organized as follows: Section~\ref{sec:background} reviews the elastic shape analysis of closed curves, Section~\ref{sec:method} details the \pkg{CLASP} architecture, Section~\ref{sec:experiments} benchmarks \pkg{CLASP} against state-of-the-art methods, Section~\ref{sec:related} reviews related work, and Section~\ref{sec:conclusion} discusses limitations and future directions.

\section{Background}
\label{sec:background}

Let $\beta:\Sph^1\to\R^p$ be absolutely continuous with $\beta'\neq0$ a.e. Its SRV transform is
\begin{equation}
q(t)=\beta'(t)/\sqrt{\norm{\beta'(t)}},\qquad q\in\Ltwo ,
\label{eq:srvf}
\end{equation}
with inverse $\beta(t)=\beta(0)+\int_0^t\norm{q(u)}q(u)\,du$. Since $\norm{q(t)}^2=\norm{\beta'(t)}$ we have $\norm{q}^2_{L^2}=\mathrm{length}(\beta)$, so unit-length curves lie on the unit sphere $\Sph^\infty\subset\Ltwo$. Closure of $\beta$ is equivalent to
\begin{equation}
\Phi(q):=\int_{\Sph^1} q(t)\norm{q(t)}\,dt=0\in\R^p .
\label{eq:closure}
\end{equation}
The \emph{pre-shape space of unit-length closed curves} is $\Cman=\{q:\norm{q}_{L^2}=1,\ \Phi(q)=0\}$, of codimension $p$ inside $\Sph^\infty$ \citep{joshi2007emmcvpr}. Two groups act on $\Cman$ by isometries: rotations $q\mapsto Oq$, $O\in SO(p)$, and reparameterizations
\begin{equation}
(q\star\gamma)(t)=q(\gamma(t))\sqrt{\gamma'(t)},\qquad \gamma\in\Gam:=\Diff^+(\Sph^1).
\label{eq:action}
\end{equation}
Crucially for closed curves, $\Gam$ contains the circle subgroup of shifts $\shift(t)=t+s \bmod 1$, for which $\gamma'\equiv1$; we write $\Gam\cong\Sph^1\rtimes\Diff^+(\Sph^1)$ to emphasize this factor. The shape space is $\mathcal{S}=\Cman/(SO(p)\times\Gam)$ and the elastic distance is
\begin{equation}
d([q_1],[q_2])=\inf_{O\in SO(p),\,s\in\Sph^1,\,\gamma}\ \arccos\inner{q_1}{O\,((q_2\star \shift)\star\gamma)} .
\label{eq:dist}
\end{equation}
The infimum in \eqref{eq:dist} is attained for closed $C^1$ curves with almost everywhere non-vanishing derivative \citep[Theorem~1]{hartman2021} but not in general for Lipschitz curves \citep{bruveris2016}, which is why $\Gam$ is completed to the semigroup of absolutely continuous non-decreasing maps.

\section{The CLASP framework}
\label{sec:method}

\begin{figure}[t]
\centering
\includegraphics[width=\linewidth]{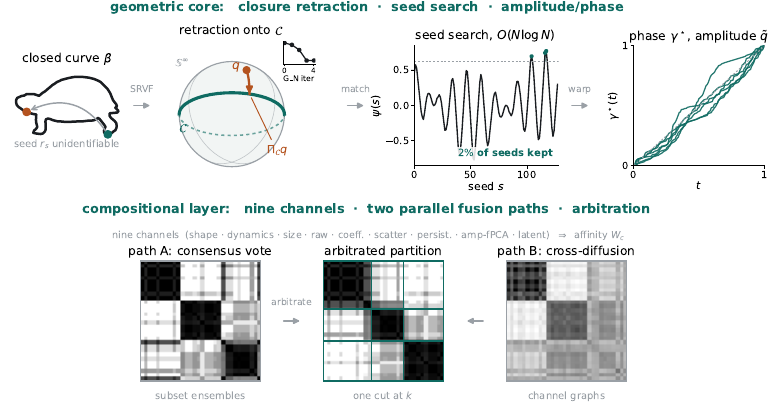}
\caption{Overview of \pkg{CLASP}. \emph{Top (geometric core):} a closed curve with two candidate seeds; the Gauss--Newton retraction onto the closure manifold, the residual falling below $10^{-13}$ in four iterations (inset); the seed objective $\psi(s)$, whose $\delta$-window (above the dotted line) retains $2\%$ of seeds (Proposition~\ref{prop:seed}); and the recovered phase $\gamma^\star$. \emph{Bottom (compositional layer):} each channel induces an affinity, the two paths fuse them in parallel, and the arbitration cuts once at $k$. Panels use MPEG-7 contours, with an illustrative three-class subset for the fusion panels.}
\label{fig:framework}
\end{figure}

\pkg{CLASP} consists of two layers. The \emph{geometric core} (Sections~\ref{sec:readout}--\ref{sec:encoder}) is an elastic matcher on the closure manifold, comprising the closure-respecting retraction, the FFT seed search, and the invariant amplitude--phase decomposition. The \emph{compositional layer} (Section~\ref{sec:compose}) turns the resulting elastic distance into one channel among several and fuses the channels without labels. Figure~\ref{fig:framework} depicts the overall architecture.

\subsection{Closure-respecting retraction}
\label{sec:readout}

Discretization, resampling, template averaging and generative modeling all produce elements $y\in\Ltwo$ that satisfy the closure constraint only approximately, so the pipeline requires a map $\rho$ that returns an ambient function to $\Cman$. We take $\rho$ to be a Gauss--Newton retraction that alternates normalization with a Newton step in the span of the rows of $D\Phi$.

\begin{proposition}[Retraction and its Jacobian]
\label{prop:jacobian}
The Fr\'echet derivative of $\Phi$ at $q$ has $k$th row $u_k(t)=e_k\norm{q(t)}+q_k(t)q(t)/\norm{q(t)}$. On the unit sphere the Gram matrix $G_{ab}=\inner{u_a}{u_b}_{L^2}$ satisfies
\begin{equation}
G = I_p + 3\int_{\Sph^1} q(t)q(t)^\top dt ,\qquad I_p\preceq G\preceq 4I_p .
\label{eq:gram}
\end{equation}
Consequently the Gauss--Newton step $\delta q=\sum_k c_k u_k$ with $Gc=-\Phi(q)$, followed by renormalization, defines a first-order retraction $\rho$ onto $\Cman$ that needs no damping; one step squares the closure residual, $\abs{\Phi(\rho(q))}\le2\abs{\Phi(q)}^2$, and is Lipschitz on the unit sphere. The step coincides with the projection used in the standard elastic-shape toolchain \citep{srivastava2011}, where the closed form \eqref{eq:gram} already appears; the bounds are new to our knowledge.
\end{proposition}

Beyond preprocessing and template averaging, the retraction also makes closure-respecting neural decoders possible; the resulting global universal-approximation guarantee (Theorem~\ref{thm:uap}) and the proximal smoothness of the closure manifold (Theorem~\ref{thm:prox}) are stated in Appendix~\ref{app:ae}. The decoder of the latent channel of Section~\ref{sec:compose} ends in this retraction.

\subsection{Efficient seed search}
\label{sec:seed}

Define the shift-only and elastic objectives
\begin{equation}
\psi(s)=\inner{q_1}{q_2\star \shift},\qquad
J(s)=\sup_{\gamma\in\Gam}\inner{q_1}{(q_2\star \shift)\star\gamma}.
\end{equation}
Taking $\gamma=\mathrm{id}$ shows $J\ge\psi$ pointwise. Let $\delta:=\sup_s\left(J(s)-\psi(s)\right)\ge0$ be the \emph{elastic gain}, i.e., the maximal improvement the warp can provide beyond a pure shift.

\begin{proposition}[Seed candidate window]
\label{prop:seed}
Let $s^\star\in\argmax_s J(s)$ and $\hat s\in\argmax_s\psi(s)$. Then
$\psi(s^\star)\ \ge\ \psi(\hat s)-\delta$, i.e.
\begin{equation}
s^\star\in S_\delta:=\{s:\ \psi(s)\ \ge\ \max_s\psi(s)-\delta\}.
\end{equation}
\end{proposition}

The proof (Appendix~\ref{app:seed}) is elementary and requires no smoothness assumptions. The window in fact contains $s^\star$ as soon as its width is at least the gain at $s^\star$ itself; a stopping rule that visits the seeds in decreasing order of $\psi$ is exact under the same condition; and a width calibrated on a sample of pairs contains the optimal seed with a prescribed probability (Proposition~\ref{prop:seedplus}). The bound is practically useful because $\psi$ can be evaluated efficiently for all seeds simultaneously:

\begin{proposition}[All seeds at once]
\label{prop:fft}
$\psi$ is the circular cross-correlation of $q_1$ and $q_2$ summed over coordinates, so $\{\psi(s)\}_{s=0}^{N-1}$ is computed exactly in $O(pN\log N)$ by FFT.
\end{proposition}

The resulting algorithm evaluates $\psi$ once, forms $S_\delta$, and runs the dynamic program only on $|S_\delta|$ seeds, giving $O(pN\log N + |S_\delta|\,N^2)$, versus $O(N\cdot N^2)$ for exhaustive search. Setting $\delta=\infty$ recovers exhaustive search, so the trade-off between accuracy and cost is governed by a single interpretable parameter. Empirically, $|S_\delta|/N$ lies between $\num{seedall.frac.min}$ and $\num{seedall.frac.max}$ at $\delta=0.15$.

In practice the elastic gain is not known in advance. Our experiments use $\delta=0.15$ and evaluate at most six candidates, as a heuristic; Table~\ref{tab:seed} quantifies the resulting trade-off between exactness and cost: the optimal seed is found for between $\num{seedall.exact6.min}$ and $\num{seedall.exact6.max}$ of the pairs, depending on the dataset, the distances differ from the exhaustive ones by at most $\num{seedall.rel6.max}$ of the mean distance, and matching is $\num{seedall.speedup.min}$ to $\num{seedall.speedup.max}$ times faster. When a domain supplies a canonical starting point, such as the back-extrapolated Time~0 of a spirometry maneuver or QRS onset in the vectorcardiogram, the search reduces to a single candidate and the procedure serves only as validation.

\subsection{Invariant amplitude--phase decomposition}
\label{sec:encoder}

Let $\mu\in\Cman$ be a template (a Karcher mean, estimated by alternating alignment and projected averaging). For each sample we solve the matching problem \eqref{eq:dist} against $\mu$ and record the minimizer $(O^\star,s^\star,\gamma^\star)$. Define
\begin{equation}
\tilde q := O^\star\big((q\star r_{s^\star})\star\gamma^\star\big)\in\Cman
\qquad\text{(amplitude)},\qquad
\psi^\star := \sqrt{(r_{s^\star}\!\circ\gamma^\star)'}
\qquad\text{(phase)} ,
\end{equation}
where $\psi^\star$ is the square-root slope function of the warp and lies on the positive orthant of the unit sphere in $L^2(\Sph^1,\R)$.

\begin{proposition}[Invariance and factorization]
\label{prop:invariance}
If the minimizer is a.e.\ unique then the map $q\mapsto\tilde q$ is invariant under the full group action: $\widetilde{O(q\star \shift\star\gamma)}=\tilde q$ for all $O\in SO(p)$, $s\in\Sph^1$, $\gamma\in\Gam$. Consequently any encoder of the form $E_a(q)=\mathcal{E}(\tilde q)$ is group-invariant, while $E_\phi(q)=\mathcal{E}_\phi(\psi^\star,s^\star)$ carries exactly the discarded information.
\end{proposition}

The decomposition treats phase as an informative output rather than as a nuisance parameter: clustering on the amplitude factor tests whether a phenotype is characterized by geometry, and clustering on the phase factor tests whether it is characterized by timing. In our target domains timing is independently informative (e.g., mechanical dispersion and maneuver rise-time), so discarding it would remove relevant signal. By default the matcher quotients the seed and the reparameterization and leaves the rotation in place, because orientation is meaningful in the target domains; the proposition concerns the exact minimizer, which the discretized matcher attains approximately (Appendix~\ref{app:core}).

The decomposition is used twice: the elastic distance it induces powers the shape channel of Section~\ref{sec:compose}, and the aligned amplitude functions feed the latent channel.

\subsection{The compositional clustering framework}
\label{sec:compose}

Curve datasets carry discriminative signal in several complementary representations (shape, dynamics, size, basis coefficients, and multiscale texture) in proportions that vary across tasks, and a pure shape quotient removes part of this signal by construction. \pkg{CLASP} therefore treats representations as \emph{channels} and clustering as \emph{fusion}: each channel is an established representation, and the contribution lies in the composition and in the label-free weighting that combines them. Algorithm~\ref{alg:compose} gives the procedure, and every default setting is listed in the repository documentation.

\textbf{Channels.} Each channel maps a sample either to a feature block (z-scored and weighted) or to a similarity graph. The \emph{shape} channel is a spectral embedding of the elastic-distance kernel of Section~\ref{sec:seed}, eigenvalue-weighted, with self-tuning local scaling \citep{zelnik2004} so that dense and sparse shape families receive comparable bandwidths. The \emph{dynamics} channel is a contrastive time-series embedding \citep{yue2022ts2vec}. The \emph{size} channel is the standardized log arc length, which restores the variable removed by the unit-length quotient, and the \emph{raw} channel consists of principal component scores of the curves on a fixed grid. The \emph{coefficients} channel consists of truncated Fourier coefficients for open curves, the signal assumed by model-based functional clustering \citep{jacques2013}, and of the magnitude spectrum of the complex contour for closed planar curves \citep{zahn1972,kuhl1982}, which is exactly invariant to rotation and seed. The \emph{scattering} channel is a training-free circular wavelet scattering of the arc-length-canonical centroid-distance profile, whose stability to deformations is guaranteed by Mallat's theorem \citep{mallat2012,anden2014}. The \emph{persistence} channel collects the lifetimes of the sublevel filtration of the same profile \citep{adams2017}, which are invariant to the nuisance group in the continuum. The \emph{amplitude-fPCA} channel contains the principal scores of elastically aligned functions \citep{tucker2013} for open curves and of the centroid-distance profile for closed curves. Finally, the \emph{latent} channel is a small variational encoder applied after the invariant decomposition of Section~\ref{sec:encoder}, whose decoder ends in the retraction of Section~\ref{sec:readout} and is of the form covered by Theorem~\ref{thm:uap}. At small $n$, the curve-derived channels are averaged over random group-orbit copies, a form of test-time augmentation justified by the orbit-invariance of the labels. The dynamics, raw, coefficients and amplitude-fPCA channels operate on the sampled curve and are not invariant to seed and reparameterization; they are kept deliberately, because they carry the timing information that the quotient discards.

\textbf{Fusion.} Channels are fused without labels through two internal paths, and neither path alone determines the partition. The \emph{consensus-vote} path enumerates the subsets of six channels (shape, dynamics, size, raw, coefficients, latent) and clusters each subset by a co-association ensemble over spectral and $k$-means restarts with a connectivity-scaled neighbor grid \citep{luxburg2007}. Unreliable contributions are down-weighted at two levels: each cluster votes with an entropy-based reliability weight \citep{huang2018lwea}, and each subset is weighted by the square of its consensus stability \citep{monti2003}. The path returns a weighted co-association matrix. The \emph{cross-diffusion} path builds one locally scaled affinity graph per channel, over all nine channels, and iterates similarity network fusion \citep{wang2014snf}, so that a noisy channel propagates only its locally confident edges rather than diluting a concatenated embedding; its consensus co-association matrix is computed in the same way. A final \emph{arbitration} step blends the two matrices, with weights given by squared stability times agreement with the single-channel partitions, and partitions the blended matrix once. The recorded arbitration and subset weights attribute each clustering to the components that produced it. The two paths have complementary strengths, with cross-diffusion performing better on the closed-shape design and several outline sets and the weighted vote on the flow--volume loops; the arbitration resolves between them within the method rather than through per-dataset model selection.

\section{Experiments}
\label{sec:experiments}

\paragraph{Baselines.} We compare against four groups of baselines. Elastic methods: \pkg{fdasrsf} \code{kmeans\_align}, elastic $k$-means \citep{ahn2026}, and Bayesian shape clustering \citep{zhang2015}, with $k$ given and with automatic $k$. Time-series clustering methods: $k$-Shape \citep{paparrizos2015kshape}, the reference method that no method significantly outperforms in the 84-method evaluation of \citet{paparrizos2025study}, applied to the rotation- and seed-comparable centroid-distance profile for multivariate closed curves. Deep clustering methods: an elastic-shape VAE \citep{rahman2026}, VANO \citep{seidman2023}, DTCR \citep{ma2019dtcr}, and TS2Vec \citep{yue2022ts2vec}. Fixed-grid methods: $k$-means on the sampled curves and on their principal components \citep{verstraete2023}. The elastic $k$-means and Bayesian rows are standard recipes on our distance matrix, and VANO, DTCR and the elastic-shape VAE are compact reimplementations (Appendix~\ref{app:config}). Following the evidence in \citet{paparrizos2025study}, we exclude frozen time-series foundation-model embeddings: the pretraining corpus of MOMENT contains the UCR archive, and frozen Chronos embeddings do not significantly outperform $k$-Shape.

\paragraph{Protocol.} The protocol follows the reference evaluation of \citet{paparrizos2025study}: every method receives the true $k$, results are averaged over independent seeded runs, and paired significance uses Wilcoxon tests with multiplicity control. We report ARI with error bars over seeds (the AMI counterparts of the three tables are provided in the repository) and invariance stress tests, namely the ARI between the partition of the original data and that of a randomly reparameterized or re-seeded copy (Table~\ref{tab:invariance}, Appendix~\ref{app:core}). The clinical datasets use 20 replicates, each a fresh subsample of at most 150 curves, and \pkg{CLASP} runs with one configuration throughout. Wall-clock time is reported separately for distance-matrix construction and for the compositional layer, since the former dominates (Appendix~\ref{app:config}).

\begin{table}[t]
\centering
\caption{Synthetic benchmark designs: mean ARI (s.d.) over the noise$\times$warp factor grid, 10 seeds per cell; the s.d.\ pools seed and factor-level variation. Bold marks the column-wise best mean.}
\label{tab:litsim}
\footnotesize
\setlength{\tabcolsep}{1.5pt}
\begin{tabular}{>{\raggedright\arraybackslash}p{2.5cm}cccccc}
\toprule
Method & \makecell{Fisher--Rao\\bumps} & \makecell{Sangalli\\$k$-mean} & funclust A (mean) & funclust B (cov.) & funclust C (phase) & \makecell{ZPS closed\\shapes} \\
\midrule
\multirow{2}{=}{$k$-means on raw samples} & 0.448 & 0.217 & \textbf{0.865} & 0.054 & 0.553 & -0.001 \\
 & (0.283) & (0.210) & (0.075) & (0.043) & (0.091) & (0.018) \\
\multirow{2}{=}{Fixed-grid PCA + $k$-means} & 0.441 & 0.209 & \textbf{0.865} & 0.054 & 0.553 & -0.002 \\
 & (0.287) & (0.204) & (0.075) & (0.043) & (0.091) & (0.018) \\
\multirow{2}{=}{\pkg{fdasrsf} \code{kmeans\_align}} & 0.494 & 0.412 & 0.326 & 0.023 & 0.253 & 0.007 \\
 & (0.376) & (0.344) & (0.052) & (0.024) & (0.080) & (0.019) \\
\multirow{2}{=}{Elastic $k$-means} & 0.332 & 0.357 & 0.260 & 0.020 & 0.209 & 0.259 \\
 & (0.331) & (0.338) & (0.111) & (0.025) & (0.113) & (0.092) \\
\multirow{2}{=}{Bayesian shape clustering} & 0.206 & 0.420 & 0.311 & 0.021 & 0.228 & 0.438 \\
 & (0.280) & (0.351) & (0.145) & (0.022) & (0.148) & (0.129) \\
\multirow{2}{=}{Bayesian shape clustering (auto-$k$)} & 0.205 & 0.287 & 0.233 & 0.048 & 0.195 & 0.401 \\
 & (0.064) & (0.188) & (0.101) & (0.021) & (0.081) & (0.077) \\
\multirow{2}{=}{DTCR} & 0.126 & 0.172 & 0.525 & 0.013 & 0.519 & 0.003 \\
 & (0.133) & (0.124) & (0.125) & (0.024) & (0.153) & (0.016) \\
\multirow{2}{=}{TS2Vec + $k$-means} & 0.260 & 0.542 & 0.713 & 0.048 & 0.538 & 0.360 \\
 & (0.241) & (0.387) & (0.083) & (0.048) & (0.124) & (0.039) \\
\multirow{2}{=}{VANO} & 0.081 & 0.140 & 0.820 & \textbf{0.065} & 0.567 & -0.002 \\
 & (0.064) & (0.117) & (0.062) & (0.031) & (0.097) & (0.014) \\
\multirow{2}{=}{Elastic-shape VAE} & 0.529 & 0.081 & 0.150 & 0.016 & 0.084 & 0.003 \\
 & (0.456) & (0.107) & (0.085) & (0.017) & (0.051) & (0.018) \\
\multirow{2}{=}{$k$-Shape} & 0.102 & 0.491 & 0.177 & 0.037 & 0.122 & 0.526 \\
 & (0.168) & (0.313) & (0.058) & (0.023) & (0.067) & (0.139) \\
\multirow{2}{=}{\pkg{CLASP}} & \textbf{0.808} & \textbf{0.602} & 0.830 & 0.063 & \textbf{0.604} & \textbf{0.994} \\
 & (0.156) & (0.368) & (0.084) & (0.035) & (0.115) & (0.014) \\
\bottomrule
\end{tabular}

\end{table}

\paragraph{Results on the synthetic designs (Table~\ref{tab:litsim}).} Across the six simulation designs \pkg{CLASP} performs best on four: the Zhang--Pati--Srivastava closed-shape design \citep{zhang2015} with ARI $\num{ari.clasp.zps_closed}$ (best baseline $\num{best.zps_closed}$), Sangalli $k$-mean \citep{sangalli2010} with $\num{ari.clasp.sangalli}$ ($\num{best.sangalli}$), Fisher--Rao bumps \citep{srivastava2011} with $\num{ari.clasp.fr_bumps}$ ($\num{best.fr_bumps}$), and funclust~C \citep{jacques2013} with $\num{ari.clasp.funclust_c}$ ($\num{best.funclust_c}$); on funclust~B every method performs at the noise floor. The single design on which \pkg{CLASP} trails is funclust~A ($\num{ari.clasp.funclust_a}$ vs $\num{best.funclust_a}$): its group-specific basis coefficients are exactly the Euclidean signal that $k$-means assumes. This behavior is expected for a shape-based method when the discriminative signal is purely Euclidean.

\begin{table}[t]
\centering
\caption{Shape-outline benchmark (UCR closed contours, full test split, and MPEG-7): mean ARI (s.d.) over 5 seeds; bold marks the column-wise best mean.}
\label{tab:shapes}
\footnotesize
\setlength{\tabcolsep}{1.1pt}
\begin{tabular}{>{\raggedright\arraybackslash}p{2.85cm}cccccccccc}
\toprule
Method & \makecell{Beetle\\Fly} & \makecell{Bird\\Chicken} & \makecell{OSU\\Leaf} & \makecell{Fish\\~} & \makecell{Herring\\~} & \makecell{Symbols\\~} & \makecell{Swedish\\Leaf} & \makecell{Arrow\\Head} & \makecell{Diatom\\Size} & \makecell{MPEG-7\\~} \\
\midrule
\multirow{2}{=}{$k$-means on raw samples} & 0.044 & -0.044 & 0.146 & 0.169 & \textbf{0.062} & 0.701 & 0.306 & 0.071 & 0.488 & 0.269 \\
 & (0.000) & (0.000) & (0.011) & (0.010) & (0.000) & (0.007) & (0.049) & (0.016) & (0.000) & (0.007) \\
\multirow{2}{=}{Fixed-grid PCA + $k$-means} & 0.044 & -0.044 & 0.152 & 0.168 & \textbf{0.062} & 0.705 & 0.305 & 0.071 & 0.488 & 0.282 \\
 & (0.000) & (0.000) & (0.006) & (0.005) & (0.000) & (0.009) & (0.049) & (0.016) & (0.000) & (0.016) \\
\multirow{2}{=}{\pkg{fdasrsf} \code{kmeans\_align}} & -0.005 & -0.026 & 0.056 & 0.045 & 0.007 & 0.536 & 0.148 & 0.207 & 0.339 & 0.203 \\
 & (0.035) & (0.017) & (0.020) & (0.034) & (0.033) & (0.027) & (0.065) & (0.048) & (0.156) & (0.011) \\
\multirow{2}{=}{Elastic $k$-means} & -0.007 & -0.034 & 0.092 & 0.376 & -0.005 & 0.654 & 0.380 & 0.317 & 0.668 & 0.413 \\
 & (0.014) & (0.027) & (0.032) & (0.105) & (0.013) & (0.088) & (0.118) & (0.118) & (0.151) & (0.019) \\
\multirow{2}{=}{Bayesian shape clustering} & -0.013 & -0.056 & 0.149 & 0.468 & 0.002 & 0.709 & 0.353 & 0.324 & 0.606 & 0.485 \\
 & (0.019) & (0.000) & (0.034) & (0.086) & (0.012) & (0.043) & (0.040) & (0.063) & (0.207) & (0.027) \\
\multirow{2}{=}{Bayesian shape clustering (auto-$k$)} & 0.014 & 0.050 & 0.188 & \textbf{0.488} & -0.010 & 0.697 & 0.395 & 0.285 & 0.607 & \textbf{0.582} \\
 & (0.018) & (0.005) & (0.028) & (0.066) & (0.016) & (0.031) & (0.036) & (0.022) & (0.076) & (0.012) \\
\multirow{2}{=}{DTCR} & 0.219 & -0.046 & 0.046 & 0.106 & 0.045 & 0.596 & 0.226 & 0.194 & 0.429 & 0.184 \\
 & (0.000) & (0.000) & (0.004) & (0.023) & (0.013) & (0.007) & (0.006) & (0.033) & (0.054) & (0.004) \\
\multirow{2}{=}{TS2Vec + $k$-means} & 0.266 & \textbf{0.262} & 0.133 & 0.075 & 0.032 & 0.603 & 0.305 & 0.226 & 0.502 & 0.306 \\
 & (0.268) & (0.063) & (0.007) & (0.007) & (0.008) & (0.010) & (0.017) & (0.018) & (0.014) & (0.011) \\
\multirow{2}{=}{VANO} & 0.213 & -0.003 & 0.044 & 0.050 & 0.043 & 0.591 & 0.169 & 0.194 & 0.415 & 0.240 \\
 & (0.075) & (0.045) & (0.002) & (0.029) & (0.006) & (0.050) & (0.019) & (0.052) & (0.044) & (0.020) \\
\multirow{2}{=}{Elastic-shape VAE} & -0.039 & -0.020 & 0.105 & 0.222 & -0.006 & 0.689 & 0.242 & 0.235 & 0.605 & 0.383 \\
 & (0.014) & (0.023) & (0.022) & (0.025) & (0.014) & (0.010) & (0.007) & (0.040) & (0.175) & (0.009) \\
\multirow{2}{=}{$k$-Shape} & 0.059 & -0.007 & \textbf{0.222} & 0.229 & 0.039 & 0.626 & 0.242 & 0.104 & 0.553 & 0.344 \\
 & (0.092) & (0.057) & (0.030) & (0.044) & (0.028) & (0.070) & (0.029) & (0.078) & (0.125) & (0.043) \\
\multirow{2}{=}{\pkg{CLASP}} & \textbf{0.497} & -0.053 & 0.190 & 0.393 & 0.046 & \textbf{0.746} & \textbf{0.563} & \textbf{0.401} & \textbf{0.985} & 0.523 \\
 & (0.294) & (0.005) & (0.021) & (0.037) & (0.019) & (0.006) & (0.023) & (0.082) & (0.015) & (0.018) \\
\bottomrule
\end{tabular}

\end{table}

\paragraph{Shape-outline benchmark (Table~\ref{tab:shapes}).} Table~\ref{tab:shapes} covers the nine UCR closed-contour test splits and the MPEG-7 CE-Shape-1 benchmark \citep{latecki2000mpeg} (1{,}400 silhouettes, 70 classes), on which \pkg{CLASP} achieves an ARI of $\num{ari.clasp.mpeg7}$, the best among the methods that are given $k$ ($\num{ari.bayes_shape.mpeg7}$ for Bayesian shape clustering), against $\num{ari.bayes_shape_autok.mpeg7}$ for Bayesian shape clustering with automatic $k$. On the UCR splits \pkg{CLASP} performs best on five datasets: DiatomSize with ARI $\num{ari.clasp.diatom}$ (best baseline $\num{best.diatom}$), Symbols with $\num{ari.clasp.symbols}$ ($\num{best.symbols}$), SwedishLeaf with $\num{ari.clasp.swedishleaf}$ ($\num{best.swedishleaf}$), ArrowHead with $\num{ari.clasp.arrowhead}$ ($\num{best.arrowhead}$), and BeetleFly with $\num{ari.clasp.beetlefly}$ ($\num{best.beetlefly}$), the last with a large variance over seeds at $n=20$. On Herring all methods perform near the noise floor, and on OSULeaf \pkg{CLASP} is within $0.04$ of $k$-Shape. On Fish ($\num{ari.clasp.fish}$ vs $\num{best.fish}$) and on BirdChicken ($n=20$), a baseline retains an advantage.

\begin{table}[t]
\centering
\caption{Clustering accuracy on the closed-loop domains and the open-curve spirometry control: mean ARI (s.d.) over 20 replicates; higher is better, and bold marks the column-wise best mean. Domains: D1 vectorcardiogram loops, D2 cardiac contours, D3 respiratory flow--volume loops, D4 gait cycles; NHANES is the open-curve control.}
\label{tab:main}
\footnotesize
\setlength{\tabcolsep}{1.8pt}
\begin{tabular}{>{\raggedright\arraybackslash}p{2.8cm}ccccc}
\toprule
Method & D1 (PTB-XL) & D2 (ACDC) & D3 (Falvo) & NHANES (open) & D4 (GaitRec) \\
\midrule
\multirow{2}{=}{$k$-means on raw samples} & 0.028 & 0.130 & 0.374 & 0.153 & \textbf{0.046} \\
 & (0.028) & (0.017) & (0.052) & (0.040) & (0.013) \\
\multirow{2}{=}{Fixed-grid PCA + $k$-means} & 0.029 & 0.129 & 0.386 & 0.153 & 0.045 \\
 & (0.028) & (0.018) & (0.056) & (0.040) & (0.015) \\
\multirow{2}{=}{\pkg{fdasrsf} \code{kmeans\_align}} & 0.037 & 0.138 & 0.249 & 0.011 & 0.028 \\
 & (0.023) & (0.022) & (0.060) & (0.020) & (0.016) \\
\multirow{2}{=}{Elastic $k$-means} & 0.045 & 0.038 & 0.154 & 0.262 & 0.028 \\
 & (0.054) & (0.020) & (0.046) & (0.154) & (0.021) \\
\multirow{2}{=}{Bayesian shape clustering} & 0.046 & 0.038 & 0.191 & 0.275 & 0.016 \\
 & (0.053) & (0.042) & (0.105) & (0.131) & (0.023) \\
\multirow{2}{=}{Bayesian shape clustering (auto-$k$)} & 0.091 & 0.045 & 0.184 & 0.122 & 0.021 \\
 & (0.056) & (0.041) & (0.096) & (0.053) & (0.034) \\
\multirow{2}{=}{DTCR} & 0.056 & 0.122 & 0.304 & 0.043 & 0.020 \\
 & (0.019) & (0.016) & (0.070) & (0.032) & (0.014) \\
\multirow{2}{=}{TS2Vec + $k$-means} & \textbf{0.111} & 0.140 & 0.525 & 0.014 & 0.036 \\
 & (0.053) & (0.019) & (0.061) & (0.020) & (0.017) \\
\multirow{2}{=}{VANO} & 0.041 & 0.145 & 0.289 & 0.079 & 0.030 \\
 & (0.034) & (0.016) & (0.049) & (0.045) & (0.013) \\
\multirow{2}{=}{Elastic-shape VAE} & 0.014 & 0.024 & 0.201 & \textbf{0.400} & 0.041 \\
 & (0.012) & (0.017) & (0.038) & (0.105) & (0.018) \\
\multirow{2}{=}{$k$-Shape} & 0.072 & 0.019 & 0.205 & 0.267 & 0.025 \\
 & (0.034) & (0.015) & (0.028) & (0.139) & (0.015) \\
\multirow{2}{=}{\pkg{CLASP}} & 0.085 & \textbf{0.183} & \textbf{0.585} & 0.127 & 0.041 \\
 & (0.061) & (0.021) & (0.060) & (0.164) & (0.014) \\
\bottomrule
\end{tabular}

\end{table}

\paragraph{Clinical domains.} Full dataset provenance is given in Appendix~\ref{app:data}. \textbf{(D1) Vectorcardiogram loops} ($p=3$): PTB-XL \citep{wagner2020ptbxl}, Kors-transform VCG validated against the measured Frank leads of the PTB Diagnostic Database; labels are three diagnostic superclasses (NORM, MI, CD). \textbf{(D2) Cardiac contours} ($p=2$): ACDC \citep{bernard2018}, left-ventricular contours from the ED/ES ground-truth masks of the 100 training patients in five balanced diagnostic groups. \textbf{(D3) Respiratory flow--volume loops} ($p=2$): the Falvo complete-maneuver corpus \citep{ibraheem2022}, the only public spirometry resource recording the closing inspiratory limb, whose participants are healthy and whose label is subject identity; NHANES expiratory spirometry serves as an \emph{open-curve} control. \textbf{(D4) Gait cycles} ($p=2$): GaitRec \citep{horsak2020gaitrec}, vertical and anterior-posterior ground-reaction-force curves time-normalized to the stance phase, with five expert-assigned classes (healthy control and hip/knee/ankle/calcaneus disorders).

\paragraph{Results on the clinical domains (Table~\ref{tab:main}).} \pkg{CLASP} reaches ARI $\num{ari.clasp.ptbxl}$ on PTB-XL against $\num{best.ptbxl}$ for the best baseline; every method is close to chance there, and with all five superclasses the two are level ($\num{ari.clasp.ptbxl5}$ vs $\num{ari.ts2vec_kmeans.ptbxl5}$), so we do not consider the PTB-XL comparison conclusive. \pkg{CLASP} reaches $\num{ari.clasp.falvo}$ on the Falvo flow--volume loops against $\num{best.falvo}$ for the best baseline, and $\num{ari.clasp.acdc}$ on the ACDC contours against $\num{best.acdc}$, where the size channel alone reaches $\num{ari.chan:size.acdc}$; both differences are significant over the replicates. On the NHANES open-curve control it reaches $\num{ari.clasp.nhanes_open}$, behind the elastic-shape VAE ($\num{best.nhanes_open}$), although its shape channel alone reaches $\num{ari.chan:shape.nhanes_open}$. On GaitRec no method exceeds chance-level agreement (best baseline ARI $\num{best.gaitrec}$; \pkg{CLASP} $\num{ari.clasp.gaitrec}$), indicating that the five diagnostic gait classes are not separable from single-side stance-phase force shape under this protocol. Across domains, a different channel is the most informative one, consistent with the compositional design.

\paragraph{Fusion regimes.} The recorded arbitration weights separate the contributions of the two paths: the cross-diffusion path receives most of the weight on the closed-shape design and on the cardiac contours, the vote path on Herring, BirdChicken and Fisher--Rao bumps, and the arbitration resolves between them within the method, reaching ARI $\num{ari.clasp.symbols}$ on Symbols and $\num{ari.clasp.zps_closed}$ on the closed-shape design without prior knowledge of which regime applies.

\paragraph{Significance.} Paired Wilcoxon tests of \pkg{CLASP} against every baseline, with one value per dataset over all three families so that replicates are not treated as independent observations, give mean $\Delta$ARI between $\num{wil.all.min}$ and $\num{wil.all.max}$, with all Holm-adjusted $p$-values below $\num{wil.all.pmax}$; on the \NumReal{} real datasets alone the gains are $\num{wil.real.min}$ to $\num{wil.real.max}$ and \num{wil.real.sig} of the eleven comparisons remain significant. \pkg{CLASP} has the best average rank ($\num{rank.clasp.all}$ against $\num{rank.second}$ for the next method), and against the best baseline of each dataset it wins on \num{vs.all.wins} datasets and loses on \num{vs.all.losses} (Appendix~\ref{app:stats}).

\paragraph{Attribution and ablation.} Without its two learned channels (TS2Vec and the latent) \pkg{CLASP} reaches a mean ARI of $\num{attr.clasp:no_learned.all}$ against $\num{attr.clasp.all}$, so the accuracy comes from the elastic geometry and the training-free descriptors. The fusion is above each single channel and above $k$-means on the concatenated channels ($\num{attr.concat_kmeans.all}$) on average, and below an oracle that picks the best channel of each dataset with the labels ($\num{attr.oracle.all}$). The two fusion paths are the components that matter; several others, including the latent channel, have no measurable effect on average (Appendix~\ref{app:ablation}).

\paragraph{Geometric-core diagnostics.} Under independent re-seeding and reparameterization of every curve, the partition of the shape channel agrees with the original at ARI $\num{inv.chan:shape.both}$ against a noise floor of $\num{inv.chan:shape.floor}$, and that of the full pipeline at $\num{inv.clasp.both}$ against $\num{inv.clasp.floor}$, the highest agreement among the methods tested; the gaps to the floor reflect the approximate matcher and, for the full pipeline, the non-invariant channels. Inside the decoder, the retraction removes the closure gap of generated curves and leaves the clustering accuracy unchanged (Appendix~\ref{app:core}).

\section{Related work}
\label{sec:related}

\textbf{Elastic shape analysis.} The SRV framework and the closed-curve pre-shape manifold are due to \citet{srivastava2011,joshi2007,joshi2007emmcvpr}; \citet{michor2005} motivate elastic metrics by the vanishing of $L^2$ geodesic distance; \citet{bauer2024} unify the elastic metric family. Registration identifiability and the pinching phenomenon are treated by \citet{marron2015} and \citet{bruveris2016}, and existence of optimal reparameterizations for closed curves by \citet{hartman2021}. The projection onto the closed-curve manifold is described algorithmically by \citet{srivastava2011}; we are not aware of a previous analysis of its conditioning or convergence, or of a statement on the reach of the manifold \citep{clarke1995,poliquin2000,adly2016}. FFT alignment of closed planar curves over starting point and rotation, without reparameterization, is due to \citet{dogan2015}.

\textbf{Deep registration and shape.} DTAN \citep{dtan2019}, temporal transformer networks \citep{lohit2019}, SrvfRegNet \citep{chen2021srvfregnet} and SrvfNet \citep{nunez2021} learn warps or distances but not a closed-curve shape representation; the elastic-shape VAE of \citet{rahman2026} treats landmark configurations and does not perform clustering. Closest to the encoder used here, \pkg{FAEclust} \citep{singh2025faeclust} clusters multi-dimensional functional data with a functional autoencoder and a shape-informed objective, but addresses open curves on an interval, without a closure constraint, a seed action, or compositional fusion. Universal approximation for manifold-valued outputs \citep{kratsios2020,kratsios2022} is chart-based and diameter-limited; Theorem~\ref{thm:uap} avoids both by projecting in the ambient space \citep{schonsheck2019}.

\textbf{Joint registration and clustering.} $k$-mean alignment \citep{sangalli2010} is the classical simultaneous procedure; \citet{zhang2015} give a Bayesian version with automatic $k$; \citet{ahn2026} give elastic $k$-means.

\textbf{Multi-view fusion and invariant descriptors.} Similarity network fusion \citep{wang2014snf} and auto-weighted multiple graph learning originate in multi-omics and multi-view clustering; to our knowledge neither has been composed with elastic shape distances or learned time-series embeddings. Consensus clustering by resampling stability is due to \citet{monti2003}; locally weighted co-association to \citet{huang2018lwea}. Fourier descriptors of closed contours go back to \citet{zahn1972} and \citet{kuhl1982}; wavelet scattering \citep{mallat2012,anden2014} provides deformation-stable, training-free multiscale features; persistence-based vectorizations are surveyed through \citet{adams2017}. Amplitude--phase separated fPCA is due to \citet{tucker2013}; to our knowledge, clustering directly on its score vectors has not previously been studied.

\section{Conclusion}
\label{sec:conclusion}

The radius $1/\sqrt5$ of Theorem~\ref{thm:prox} (Appendix~\ref{app:ae}) is not sharp. Proposition~\ref{prop:seed} bounds the candidate set in terms of the elastic gain $\delta$, which is not known in advance; the default used in our experiments is a heuristic that can miss the optimal seed, and Table~\ref{tab:seed} quantifies the trade. The compositional layer keeps four channels that are not invariant, so the full pipeline is invariant to seed and reparameterization only approximately (Table~\ref{tab:invariance}), and several of its components have no measurable effect on average (Appendix~\ref{app:ablation}). On the clinical domains no method is uniformly best. One limitation of the pure quotient is inherited from the SRV transform itself: rescaling every curve to unit length discards size, which is the most informative single variable on the cardiac contours. The size channel of Section~\ref{sec:compose} restores this information, and its contribution is quantified in the ablation study (Appendix~\ref{app:ablation}).

We introduced \pkg{CLASP}, a unified framework for the unsupervised clustering of closed curves. By combining a closure-respecting retraction, an FFT-based seed search, and an invariant amplitude--phase decomposition with a label-free compositional fusion of standard information channels, \pkg{CLASP} has a geometric core that is invariant to seed and reparameterization by construction and reduces the matching cost by an order of magnitude relative to exhaustive search. Across real-world and simulated benchmarks, \pkg{CLASP} was the most stable method tested under nuisance re-draws (Table~\ref{tab:invariance}). When a dataset's discriminative signal is purely Euclidean, as in coefficient-based simulation designs, $k$-means on the raw samples remains marginally preferable. Future work includes a sharper radius of proximal smoothness, a leaner fusion layer evaluated on held-out datasets, and a stronger joint optimizer for the $SO(p)$ quotient.

\bibliography{refs}

\appendix
\section{Universal approximation for closure-respecting decoders}
\label{app:ae}

The retraction of Proposition~\ref{prop:jacobian} turns any Hilbert-space universal approximator into a globally approximating decoder onto $\Cman$. The encoder--decoder architecture follows the functional-autoencoder design of \citet{singh2025faeclust}, adapted to the closure manifold. The advantage of an \emph{ambient} projection over an exponential-map chart is that the guarantee carries no diameter restriction: chart-based manifold decoders are limited to compact sets whose diameter depends on curvature and injectivity radius \citep{kratsios2022}. Reach theory \citep{federer1959} is finite-dimensional, and in a Hilbert space a closed set need not admit a nearest point; the appropriate substitute is proximal smoothness \citep{clarke1995,poliquin2000}, which Theorem~\ref{thm:prox} establishes for $\Cman$. Throughout, $\rho_1$ is one step of the retraction (Eq.~\eqref{eq:step}), $\rho_T$ normalizes its argument and applies $\rho_1$ $T$ times, and $L$ is the Lipschitz constant of $\rho_1$ on the unit sphere (Proposition~\ref{prop:jacobian}).

\paragraph{Decoder class.} Let $\mathcal T_n$ be the real trigonometric polynomials of degree at most $n$ on $\Sph^1$ and $\sigma$ the ELU activation, applied coordinatewise. A \emph{functional decoder} is a map $\mathcal D:\R^s\to\Ltwo$ of the form
\begin{equation}
\mathcal D(x)(t)=W_2(t)\,\sigma\big(W_1(t)\,g(x)+b(t)\big),
\label{eq:decoder}
\end{equation}
where $g:\R^s\to\R^m$ is a feedforward network with ELU activations and at least one hidden layer, and the entries of $W_1\in\mathcal T_n^{p\times m}$, $b\in\mathcal T_n^{p}$, $W_2\in\mathcal T_n^{p\times p}$ are trainable. We write $\mathfrak D$ for the union over $m$, $n$ and the widths of $g$. The decoder of the latent channel (Section~\ref{sec:compose}) is the member with $m=8p$, a Fourier basis of $24$ functions, and hidden widths $(16,32)$ in $g$; it is followed by the retraction $\rho_T$ with $T=5$.

\begin{theorem}[Global universal approximation on $\Cman$]
\label{thm:uap}
Let $f:\R^s\to\Cman$ be continuous and $T\ge1$. For every compact $E\subset\R^s$ and every $\varepsilon>0$ there is a functional decoder $\mathcal{D}$ of the form \eqref{eq:decoder} such that
\begin{equation}
\sup_{x\in E}\ \norm{\rho_T(\mathcal{D}(x))-f(x)}_{L^2}<\varepsilon .
\end{equation}
More precisely, if $\eta:=\sup_{x\in E}\norm{\mathcal D(x)-f(x)}<\tfrac12$, then the left-hand side is at most $2L^T\eta$, every output $\rho_T(\mathcal D(x))$ has unit norm, and its closure residual is at most $\tfrac12(8\eta)^{2^T}$. No constraint is placed on $\mathrm{diam}(E)$.
\end{theorem}

\begin{theorem}[Proximal smoothness of the closure manifold]
\label{thm:prox}
$\Cman$ is uniformly prox-regular with radius $1/\sqrt5$: every $y\in\Ltwo$ with $\mathrm{dist}(y,\Cman)<1/\sqrt5$ has a unique nearest point $\Pi_\Cman(y)\in\Cman$, and $\Pi_\Cman$ is Lipschitz with constant $(1-\sqrt5\varrho)^{-1}$ on $\{y:\mathrm{dist}(y,\Cman)\le\varrho\}$ for every $\varrho<1/\sqrt5$. Consequently, Theorem~\ref{thm:uap} holds with the metric projection $\Pi_\Cman$ in place of $\rho_T$.
\end{theorem}

Theorem~\ref{thm:uap} is stated for the map that is implemented, namely the retraction unrolled for a fixed number of iterations so that it remains differentiable.

\section{Proofs}
\label{app:theory}

Throughout the appendix $\abs{\cdot}$ is the Euclidean norm on $\R^p$ (and the operator norm for matrices), $\norm{\cdot}$ and $\inner{\cdot}{\cdot}$ are the norm and inner product of $H:=\Ltwo$, $\Sph^\infty$ is the unit sphere of $H$, and $N(y)=y/\norm{y}$. Let
\[
h(a)=a\abs{a},\qquad M(a)=\abs{a}I_p+\frac{aa^\top}{\abs{a}}\ \ (a\neq0),\qquad M(0)=0 ,
\]
so that $\Phi(q)=\int h(q(t))\,dt$ and $u_k(t)=M(q(t))e_k$. For $q\in H$ let $A(q):\R^p\to H$, $A(q)\lambda=M(q(\cdot))\lambda=\sum_k\lambda_ku_k$.

For $q$ on the unit sphere, one step of the retraction is
\begin{equation}
\rho_1(q)=\frac{q+\tau}{\norm{q+\tau}},\qquad \tau=\delta q-\inner{\delta q}{q}q,\qquad \delta q=\sum\nolimits_k c_ku_k,\qquad Gc=-\Phi(q),
\label{eq:step}
\end{equation}
and $\rho_T$ normalizes its argument and applies $\rho_1$ $T$ times. We prove: \textup{(a)} $G=I_p+3\int qq^\top dt$ with $I_p\preceq G\preceq4I_p$, and $\inner{q}{u_k}=2\Phi_k(q)$; \textup{(b)} $\rho_1$ is defined on the whole sphere, fixes every point of $\Cman$, and $\abs{\Phi(\rho_1(q))}\le2\abs{\Phi(q)}^2$, hence $\abs{\Phi(\rho_T(q))}\le\tfrac12(2\abs{\Phi(q)})^{2^T}$; \textup{(c)} $\rho_1$ is Lipschitz on the unit sphere with an absolute constant.

\begin{lemma}
\label{lem:phi}
For all $a,b\in\R^p$: \textup{(i)} $\abs{h(a)-h(b)}\le(\abs a+\abs b)\abs{a-b}$; \textup{(ii)} $\abs{M(a)-M(b)}\le2\abs{a-b}$; \textup{(iii)} $\abs{h(b)-h(a)-M(a)(b-a)}\le\abs{b-a}^2$. Consequently $\Phi:H\to\R^p$ is continuously Fr\'echet differentiable with $D\Phi(q)v=\int M(q)v\,dt=(\inner{u_k}{v})_{k}=A(q)^*v$, and for all $q,q',v\in H$
\begin{align}
\abs{\Phi(q)-\Phi(q')}&\le(\norm q+\norm{q'})\norm{q-q'}, \label{eq:philip}\\
\abs{D\Phi(q)-D\Phi(q')}=\abs{A(q)-A(q')}&\le2\norm{q-q'}, \label{eq:dphilip}\\
\abs{\Phi(q+v)-\Phi(q)-D\Phi(q)v}&\le\norm v^2 . \label{eq:phirem}
\end{align}
\end{lemma}

\begin{proof}
(i) $a\abs a-b\abs b=(a-b)\abs a+b(\abs a-\abs b)$. (ii) $M$ is positively homogeneous of degree one and smooth away from the origin. For $a\ne0$, $\hat a=a/\abs a$ and $v=\alpha\hat a+w$ with $w\perp\hat a$, a direct computation gives $DM(a)[v]=\alpha(I+\hat a\hat a^\top)+w\hat a^\top+\hat aw^\top$, whose eigenvalues are $\alpha$ and $\tfrac12\big(3\alpha\pm\sqrt{\alpha^2+4\abs w^2}\big)$. With $\alpha^2+\abs w^2=1$ the largest modulus is $\tfrac12\big(3\abs\alpha+\sqrt{4-3\alpha^2}\big)\le2$. Integrating along the segment $[a,b]$ gives (ii) when the segment avoids the origin; if it contains the origin then $\abs a+\abs b=\abs{a-b}$ and $\abs{M(a)-M(b)}\le\abs{M(a)}+\abs{M(b)}=2\abs a+2\abs b$. (iii) $h$ is $C^1$ with $Dh=M$ (at the origin $h(v)=o(\abs v)$), so $h(b)-h(a)-M(a)(b-a)=\int_0^1\big(M(a+s(b-a))-M(a)\big)(b-a)\,ds$, and (ii) bounds the integrand by $2s\abs{b-a}^2$.

Integrating (i)--(iii) over $\Sph^1$ and applying the Cauchy--Schwarz inequality gives \eqref{eq:philip}--\eqref{eq:phirem}; in particular $D\Phi(q)$ is a bounded operator with $\abs{D\Phi(q)}\le2\norm q$, \eqref{eq:phirem} is Fr\'echet differentiability, and \eqref{eq:dphilip} is continuity of the derivative.
\end{proof}

\subsection{Proof of Proposition~\ref{prop:jacobian}}
\label{app:jacobian}

\emph{Part (a).} $M(a)$ is symmetric and $M(a)^2=\abs a^2(I+\hat a\hat a^\top)^2=\abs a^2I+3aa^\top$, so
\[
G=A(q)^*A(q)=\int M(q)^2\,dt=\norm q^2I_p+3\int qq^\top dt ,
\]
which is \eqref{eq:gram} on the unit sphere. The matrix $S:=\int qq^\top dt$ is positive semidefinite with trace $\norm q^2=1$, hence $0\preceq S\preceq I$ and $I\preceq G\preceq4I$. Finally $\inner q{u_k}=\int\big(q_k\abs q+q_k\abs q\big)dt=2\Phi_k(q)$, which vanishes on $\Cman$; the Gram matrix of $q,u_1,\dots,u_p$ there is therefore $\mathrm{diag}(1,G)\succeq I_{p+1}$.

\emph{Part (b).} Let $q\in\Sph^\infty$, $r=\Phi(q)$, $c=-G^{-1}r$, $\delta q=A(q)c$ and $a:=r^\top G^{-1}r$. Then $\norm{\delta q}^2=c^\top Gc=a$ and, by part (a), $\inner{\delta q}{q}=2c^\top r=-2a$. The tangential step is $\tau=\delta q+2aq$, with $\inner\tau q=0$ and
\begin{equation}
\norm\tau^2=a-4a^2\ \ge0 ,\qquad\norm{q+\tau}^2=1+a-4a^2\ \ge1 .
\label{eq:tau}
\end{equation}
If $r=0$ then $\tau=0$ and $\rho_1(q)=q$, so $\rho_1$ fixes $\Cman$. In general $D\Phi(q)\delta q=Gc=-r$ and $D\Phi(q)q=(\inner{u_k}{q})_k=2r$, so by \eqref{eq:phirem}
\[
\Phi(q+\tau)=r+D\Phi(q)\tau+R=4a\,r+R,\qquad\abs R\le\norm\tau^2=a-4a^2 .
\]
$\Phi$ is positively homogeneous of degree two, hence $\Phi(\rho_1(q))=\Phi(q+\tau)/\norm{q+\tau}^2$ and
\[
\abs{\Phi(\rho_1(q))}\le\frac{4a\abs r+a-4a^2}{1+a-4a^2}\le a\,(1+4\abs r) .
\]
To bound $a$, note that for every unit vector $e$, $(e^\top r)^2=\big(\int(e^\top q)\abs q\,dt\big)^2\le\int(e^\top q)^2dt\int\abs q^2dt=e^\top Se$, i.e.\ $rr^\top\preceq S$. Then $G\succeq I+3rr^\top$ and $a\le r^\top(I+3rr^\top)^{-1}r=\abs r^2/(1+3\abs r^2)$. Altogether
\begin{equation}
\abs{\Phi(\rho_1(q))}\le\frac{1+4\abs r}{1+3\abs r^2}\,\abs r^2\le2\abs r^2 ,
\label{eq:quad}
\end{equation}
since $(1+4s)/(1+3s^2)\le1.76$ on $[0,1]$ and $\abs r\le\int\abs q^2=1$. Iterating $r_{t+1}\le2r_t^2$ gives $2r_T\le(2r_0)^{2^T}$.

\emph{Part (c).} For $q,q'\in\Sph^\infty$ write $\Delta=\norm{q-q'}$. By Lemma~\ref{lem:phi}, $\abs{r-r'}\le2\Delta$ and $\abs{A-A'}\le2\Delta$; also $\abs{A}=\abs{G}^{1/2}\le2$, $\abs r\le1$, and $\abs{G-G'}\le3\int\abs{qq^\top-q'q'^\top}dt\le3\int(\abs q+\abs{q'})\abs{q-q'}dt\le6\Delta$. Since $G,G'\succeq I$, $\abs{G^{-1}-G'^{-1}}\le6\Delta$, so $\abs{c-c'}\le8\Delta$ with $\abs c\le1$; then $\norm{\delta q-\delta q'}\le\abs{A-A'}\abs c+\abs{A'}\abs{c-c'}\le18\Delta$, $\abs{a-a'}\le10\Delta$ with $a\le1$, and $\norm{\tau-\tau'}\le18\Delta+2(10+1)\Delta=40\Delta$. By \eqref{eq:tau} both $q+\tau$ and $q'+\tau'$ lie outside the open unit ball, where $N$ coincides with the metric projection onto the closed unit ball and is therefore $1$-Lipschitz. Hence $\norm{\rho_1(q)-\rho_1(q')}\le41\Delta$. \hfill$\square$

\subsection{Proof of Theorem~\ref{thm:uap}}
\label{app:uap}

\begin{lemma}[Ambient universal approximation]
\label{lem:ambient}
Let $E\subset\R^s$ be compact and $F:E\to H$ continuous. For every $\varepsilon>0$ there is $\mathcal D\in\mathfrak D$ with $\sup_{x\in E}\norm{\mathcal D(x)-F(x)}<\varepsilon$.
\end{lemma}

\begin{proof}
\emph{Step 1.} Let $P_n$ be the orthogonal projection of $H$ onto $\mathcal T_n^p$. $P_n\to I$ strongly and $\abs{P_n}\le1$, so the convergence is uniform on the compact set $F(E)$; fix $n_0$ with $\sup_E\norm{P_{n_0}F(x)-F(x)}<\varepsilon/3$ and put $F_0=P_{n_0}F$. Its Fourier coefficients are continuous in $x$, so $(x,t)\mapsto F_0(x)(t)$ is continuous on $E\times\Sph^1$ and bounded, say by $R$ in every coordinate.

\emph{Step 2.} $\sigma$ is an increasing homeomorphism of $\R$ onto $(-1,\infty)$ and is $1$-Lipschitz. Let $\lambda=R+1$ and $u(x,t)=\sigma^{-1}\big(F_0(x)(t)/\lambda\big)$, which is continuous on $E\times\Sph^1$ and satisfies $\lambda\sigma(u(x,\cdot))=F_0(x)$.

\emph{Step 3.} The family $\{u(x,\cdot)\}_{x\in E}$ is bounded and equicontinuous, so its Fej\'er means converge uniformly in $t$ and in $x$: there is $n\ge n_0$ and continuous coefficient functions $\alpha:E\to\R^{m}$, $m=p(2n+1)$, with $\sup_{x,t}\abs{W_1(t)\alpha(x)-u(x,t)}<\varepsilon/(3\lambda)$, where $W_1(t)\in\R^{p\times m}$ lists the $2n+1$ Fourier basis functions for each coordinate. Let $\kappa=\sup_t\abs{W_1(t)}$.

\emph{Step 4.} By the universal approximation theorem for feedforward networks with a non-polynomial activation \citep{leshno1993}, there is $g$ with $\sup_E\abs{g(x)-\alpha(x)}<\varepsilon/(3\lambda\kappa)$. Take $b=0$ and $W_2=\lambda I_p$. Since $\sigma$ is $1$-Lipschitz,
\[
\abs{\mathcal D(x)(t)-F_0(x)(t)}=\lambda\abs{\sigma(W_1(t)g(x))-\sigma(u(x,t))}\le\lambda\abs{W_1(t)g(x)-u(x,t)}<\tfrac23\varepsilon
\]
for all $x,t$, hence $\norm{\mathcal D(x)-F(x)}<\varepsilon$.
\end{proof}

\begin{proof}[Proof of Theorem~\ref{thm:uap}]
By Proposition~\ref{prop:jacobian}(c), $\rho_1$ is $L$-Lipschitz on $\Sph^\infty$ with $L\le41$, and $N$ is $2$-Lipschitz on $\{\norm y\ge\tfrac12\}$; hence $\rho_T=\rho_1^{T}\circ N$ is $2L^T$-Lipschitz there. Let $\eta<\min\{\tfrac12,\varepsilon/(2L^T)\}$ and choose $\mathcal D\in\mathfrak D$ with $\sup_E\norm{\mathcal D(x)-f(x)}\le\eta$ by Lemma~\ref{lem:ambient}. Then $\norm{\mathcal D(x)}\ge\tfrac12$ because $\norm{f(x)}=1$, and $\rho_T(f(x))=f(x)$ because $f(x)\in\Cman$ (Proposition~\ref{prop:jacobian}(b)). Therefore
\[
\sup_{x\in E}\norm{\rho_T(\mathcal D(x))-f(x)}=\sup_{x\in E}\norm{\rho_T(\mathcal D(x))-\rho_T(f(x))}\le2L^T\eta<\varepsilon .
\]
For the residual, \eqref{eq:philip} on the sphere gives $\abs{\Phi(N(\mathcal D(x)))}=\abs{\Phi(N(\mathcal D(x)))-\Phi(f(x))}\le2\norm{N(\mathcal D(x))-f(x)}\le4\eta$, and Proposition~\ref{prop:jacobian}(b) gives $\abs{\Phi(\rho_T(\mathcal D(x)))}\le\tfrac12(8\eta)^{2^T}$. No step uses a chart of $\Cman$ or a bound on $\mathrm{diam}(E)$.
\end{proof}

\subsection{Proof of Theorem~\ref{thm:prox}}
\label{app:prox}

Let $F:H\to\R^{1+p}$, $F(q)=\big(\tfrac12(\norm q^2-1),\ \Phi(q)\big)$, so that $\Cman=F^{-1}(0)$ is closed. By Lemma~\ref{lem:phi}, $F$ is continuously differentiable with $DF(q)v=(\inner qv,\,D\Phi(q)v)$ and $DF(q)^*\lambda=\lambda_0q+\sum_{k\ge1}\lambda_ku_k$.

\emph{Uniform transversality.} For $x\in\Cman$, $DF(x)DF(x)^*=\mathrm{diag}(1,G)\succeq I$ by Proposition~\ref{prop:jacobian}(a), so $DF(x)$ is onto and
\begin{equation}
\norm{DF(x)^*\lambda}\ge\abs\lambda\qquad\text{for all }\lambda\in\R^{1+p} .
\label{eq:transv}
\end{equation}

\emph{The normal inequality.} Let $x,x'\in\Cman$, $d=x'-x$ and $\zeta=DF(x)^*\lambda$. Since $F(x)=F(x')=0$,
\[
DF(x)d=-R,\qquad R:=F(x')-F(x)-DF(x)d=\big(\tfrac12\norm d^2,\ \Phi(x')-\Phi(x)-D\Phi(x)d\big),
\]
and $\abs R\le\sqrt{\tfrac14+1}\,\norm d^2$ by \eqref{eq:phirem}. With \eqref{eq:transv},
\begin{equation}
\inner{\zeta}{x'-x}=\lambda^\top DF(x)d=-\lambda^\top R\le\frac{\sqrt5}{2}\abs\lambda\norm d^2\le\frac{\sqrt5}{2}\norm\zeta\,\norm{x'-x}^2 .
\label{eq:normalineq}
\end{equation}

\emph{Proximal normals.} If $\zeta$ is a proximal normal to $\Cman$ at $x$, then $x$ minimizes $\tfrac12\norm{x+s\zeta-x'}^2$ over $x'\in\Cman$ for some $s>0$. As $x$ is a regular point of the continuously differentiable constraint $F=0$, the Lagrange multiplier rule \citep[Section~9.3, Theorem~1]{luenberger1969} gives $s\zeta=DF(x)^*\lambda$ for some $\lambda$. Hence \eqref{eq:normalineq} holds for every proximal normal: with $r=1/\sqrt5$, every nonzero proximal normal is realized by an $r$-ball in the sense of \citet{clarke1995}. For a closed subset of a Hilbert space this is equivalent to uniform prox-regularity with constant $r$, and it implies that the metric projection is single-valued on $\{\mathrm{dist}(\cdot,\Cman)<r\}$ and Lipschitz with constant $r/(r-\varrho)$ on $\{\mathrm{dist}(\cdot,\Cman)\le\varrho\}$ for $\varrho<r$ \citep[Theorem~4.1 and Lemma~4.2]{poliquin2000}; no weak closedness is required.

\emph{Metric-projection form of Theorem~\ref{thm:uap}.} If $\sup_E\norm{\mathcal D(x)-f(x)}\le\varrho<1/\sqrt5$ then, since $\Pi_\Cman(f(x))=f(x)$, $\sup_E\norm{\Pi_\Cman(\mathcal D(x))-f(x)}\le\varrho/(1-\sqrt5\varrho)$. \hfill$\square$

\subsection{Proof of Propositions~\ref{prop:seed} and \ref{prop:fft}}
\label{app:seed}

We prove the following refinement, of which Proposition~\ref{prop:seed} is a consequence.

\begin{proposition}
\label{prop:seedplus}
Let $s^\star\in\argmax_sJ(s)$ and let $\delta^\star:=J(s^\star)-\psi(s^\star)$ be the elastic gain at $s^\star$.
\begin{enumerate}[label=(\roman*),leftmargin=*,itemsep=1pt,topsep=2pt]
\item $s^\star\in S_\delta$ for every $\delta\ge\delta^\star$.
\item Visit the seeds in decreasing order of $\psi$, keep the best score $J_{\mathrm{best}}$ found so far, and stop at the first seed with $\psi(s)<J_{\mathrm{best}}-\delta$. If $\delta\ge\delta^\star$, this rule returns $\max_sJ(s)$, and it never visits a seed outside $S_\delta$.
\item For a pair of curves, let $g:=\max_s\psi(s)-\psi(s^\star)$ be the smallest width whose window contains an optimal seed. Draw $m+1$ pairs uniformly without replacement from the pairs of a dataset, compute $g_1,\dots,g_m$ by exhaustive search, and let $\hat\delta$ be their $\lceil(1-\alpha)(m+1)\rceil$-th smallest value. Then the window $S_{\hat\delta}$ of the remaining pair contains an optimal seed with probability at least $1-\alpha$.
\end{enumerate}
\end{proposition}

\emph{Part (i).} Let $s^\star$ maximize $J$, $\hat s$ maximize $\psi$, and $\delta^\star=J(s^\star)-\psi(s^\star)$. Then
\[
\psi(s^\star)=J(s^\star)-\delta^\star\ \ge\ J(\hat s)-\delta^\star\ \ge\ \psi(\hat s)-\delta^\star ,
\]
by optimality of $s^\star$ for $J$ and $J\ge\psi$. Hence $s^\star\in S_\delta$ whenever $\delta\ge\delta^\star$, in particular whenever $\delta\ge\sup_s(J(s)-\psi(s))$, which is Proposition~\ref{prop:seed}.

\emph{Part (ii).} The first seed visited is $\hat s$, so $J_{\mathrm{best}}\ge\psi(\hat s)$ from then on and every visited seed has $\psi(s)\ge J_{\mathrm{best}}-\delta\ge\max\psi-\delta$: the rule only visits seeds of $S_\delta$. Suppose it stops with a maximizer $s^\star$ unvisited, where $\delta\ge J(s^\star)-\psi(s^\star)$. Seeds are visited in decreasing order of $\psi$, so $\psi(s^\star)<J_{\mathrm{best}}-\delta\le J_{\mathrm{best}}-J(s^\star)+\psi(s^\star)$, i.e.\ $J(s^\star)<J_{\mathrm{best}}$, contradicting optimality. Hence the rule returns $\max_sJ(s)$.

\emph{Part (iii).} The pairs are drawn without replacement from a finite set, so $(g_1,\dots,g_{m+1})$ is exchangeable and the rank of $g_{m+1}$ among them is stochastically no larger than a uniform rank. With $\hat\delta$ the $\lceil(1-\alpha)(m+1)\rceil$-th smallest of $g_1,\dots,g_m$, $\Pr(g_{m+1}\le\hat\delta)\ge\lceil(1-\alpha)(m+1)\rceil/(m+1)\ge1-\alpha$, the split-conformal argument \citep{vovk2005,lei2018}. By definition of $g$, the window $S_{\hat\delta}$ of the new pair contains an optimal seed exactly when $g_{m+1}\le\hat\delta$.

All three statements use only $J\ge\psi$ and the definition of the maximizers, so they hold verbatim for the scores computed by the discretized matcher, which initializes every candidate at $\psi(s)$ and accepts a warp only if it increases the score.

\emph{Proposition~\ref{prop:fft}.} On the grid $t_i=i/N$, $\psi(s)=\frac1N\sum_{i}\sum_{d}q_1[i,d]\,q_2[(i+s)\bmod N,d]$, the sum over $d$ of the circular cross-correlations of $q_1[\cdot,d]$ with $q_2[\cdot,d]$. By the correlation theorem this equals $\frac1N\sum_d\mathcal{F}^{-1}(\overline{\mathcal{F}(q_1[\cdot,d])}\cdot\mathcal{F}(q_2[\cdot,d]))$, computable in $O(N\log N)$ per coordinate. \hfill$\square$

\subsection{Proof of Proposition~\ref{prop:invariance}}
\label{app:invariance}

Let $\mathcal G=SO(p)\times(\Sph^1\rtimes\Diff^+(\Sph^1))$ act on $\Cman$ by $g\cdot q=O((q\star \shift)\star\gamma)$; the action is by isometries of $L^2$ and preserves both $\norm{q}=1$ and $\Phi(q)=0$. Let $\mu\in\Cman$ be fixed and define the alignment map $\mathcal A(q)=\argmin_{g\in\mathcal G}\norm{\mu-g\cdot q}$, assumed a.e.\ unique, and $\tilde q=\mathcal A(q)\cdot q$. For $h\in\mathcal G$,
\[
\mathcal A(h\cdot q)=\argmin_{g}\norm{\mu-g\cdot(h\cdot q)}=\argmin_{g}\norm{\mu-(gh)\cdot q}=\mathcal A(q)h^{-1} ,
\]
so $\widetilde{h\cdot q}=\mathcal A(h\cdot q)\cdot(h\cdot q)=(\mathcal A(q)h^{-1}h)\cdot q=\tilde q$. Hence $q\mapsto\tilde q$ and any $\mathcal{E}(\tilde q)$ are $\mathcal G$-invariant, and the phase $\psi^\star=\sqrt{(r_{s^\star}\circ\gamma^\star)'}$ carries the information the amplitude discards. The same argument applies to any subgroup that is quotiented; the default pipeline quotients $\Sph^1\rtimes\Diff^+(\Sph^1)$ and not $SO(p)$. \hfill$\square$

Uniqueness of $\mathcal A$ can fail on a measure-zero set of curves with a nontrivial stabilizer (e.g., a circle); on such orbits $\tilde q$ is defined up to the stabilizer. The statement concerns the exact minimizer, which the matcher of Algorithm~\ref{alg:match} computes approximately.

\section{Algorithms}
\label{app:algos}

\begin{algorithm}[!ht]
\caption{Elastic match of two closed curves (the benchmark uses $\delta=0.15$, $m=6$, two rounds, no rotation)}
\label{alg:match}
\begin{algorithmic}[1]
\State \textbf{Input} $q_1,q_2\in\Cman$ on an $N$-grid; width $\delta$; cap $m$; rounds $R$
\State $\psi\gets$ \Call{FFTCrossCorrelate}{$q_1,q_2$} \Comment{$O(pN\log N)$, all $N$ seeds}
\State $S\gets\{s:\psi(s)\ge\max\psi-\delta\}$; \textbf{if} $|S|>m$ keep the $m$ seeds with the largest $\psi$ \Comment{Proposition~\ref{prop:seed}}
\For{$s\in S$}
  \State $\text{score}\gets\psi(s)$;\ \ $g\gets\mathrm{id}$ \Comment{the identity warp is feasible}
  \For{$r=1,\dots,R$}
    \State $\gamma\gets$ \Call{DynamicProgram}{$q_1,\ (q_2\star r_s)\star g$} \Comment{slopes in $\{\tfrac13,\tfrac12,\tfrac23,1,\tfrac32,2,3\}$}
    \State $c\gets\inner{q_1}{(q_2\star r_s)\star(g\circ\gamma)}$ \Comment{one group element applied to $q_2$}
    \State \textbf{if} $c\le\text{score}$ \textbf{break};\ \ \textbf{else} $\text{score}\gets c$, $g\gets g\circ\gamma$
  \EndFor
  \State keep $(s,g)$ if score improved
\EndFor
\State \Return $\arccos(\text{best score})$ and the minimizer $(s^\star,\gamma^\star)$
\end{algorithmic}
\end{algorithm}

With the rotation quotient on, $\psi$ is replaced by its maximum over $SO(p)$, which is also computed for all seeds at once from $p^2$ cross-correlations, and each round ends with a Procrustes rotation. The adaptive rule of Proposition~\ref{prop:seedplus}(ii) visits $S$ in decreasing order of $\psi$ and breaks out of the outer loop at the first $s$ with $\psi(s)<\text{best score}-\delta$. For open curves the seed is held at $s=0$. Each unordered pair is matched once, with the lower-indexed curve as $q_1$.

\begin{algorithm}[!ht]
\caption{Compositional layer of \pkg{CLASP}}
\label{alg:compose}
\begin{algorithmic}[1]
\State \textbf{Input} curves $\beta_1,\dots,\beta_n$; elastic distance matrix $D$ (Algorithm~\ref{alg:match}); number of clusters $k$
\State \textbf{Channels.} Compute the nine blocks $Z_v$; scale each to unit standard deviation and multiply by its weight
\State \textbf{if} $n<40$: average the vote-path blocks other than shape over $8$ random orbit copies of the data
\Statex
\Function{Consensus}{$Z$} \Comment{returns a partition and its co-association matrix}
  \State run spectral clustering on $k$-nearest-neighbor graphs with $b,2b,3b,5b$ neighbors, $b=\mathrm{round}(\ln n)$, three restarts each, and three $k$-means restarts
  \State $A\gets$ co-association of these partitions, each cluster weighted by its entropy-based reliability
  \State \Return average-linkage cut of $1-A$ at $k$, and $A$
\EndFunction
\Statex
\State \textbf{Vote path.} \textbf{for} every subset $U$ of $\{$shape, dynamics, size, raw, coefficients, latent$\}$ except $\{$size$\}$:
\State \quad $(\ell_U,A_U)\gets$ \Call{Consensus}{$[Z_v]_{v\in U}$};\ \ $w_U\gets\sigma(A_U)^2$ with $\sigma(A)=1-4\,\overline{A(1-A)}$
\State $C_{\mathrm{vote}}\gets\sum_Uw_U\,\mathbf 1[\ell_U(i)=\ell_U(j)]\big/\sum_Uw_U$
\State \textbf{Diffusion path.} One affinity graph per channel ($D$ for shape, Euclidean distances between rows of $Z_v$ otherwise); similarity network fusion; $Z_{\mathrm{f}}\gets$ spectral embedding of the fused graph
\State $(\,\cdot\,,C_{\mathrm{diff}})\gets$ \Call{Consensus}{$Z_{\mathrm f}$}
\State \textbf{Arbitration.} For each path $X$: $a_X\gets$ mean ARI between the cut of $C_X$ and the partitions $\ell_{\{v\}}$ of the single vote channels; $w_X\gets\sigma(C_X)^2a_X$ \ ($w_X\gets\sigma(C_X)^2$ if $n<40$)
\State \Return average-linkage cut of $1-(w_{\mathrm{vote}}C_{\mathrm{vote}}+w_{\mathrm{diff}}C_{\mathrm{diff}})/(w_{\mathrm{vote}}+w_{\mathrm{diff}})$ at $k$
\end{algorithmic}
\end{algorithm}

\section{Supplementary experimental details and results}
\label{app:supp}

\subsection{Details on the benchmark methods and their configuration}
\label{app:config}
All methods receive the true number of clusters $k$.
\begin{description}[leftmargin=1.2em,itemsep=1pt,topsep=2pt]
  \item[$k$-means and PCA] $k$-means on the sampled curves, and on their first principal component scores \citep{verstraete2023}.
  \item[\code{kmeans\_align}] The implementation of $k$-mean alignment \citep{sangalli2010} in the Python package \pkg{fdasrsf}. The routine is univariate, so it is applied to each coordinate function, and the per-coordinate partitions are combined by a co-association matrix.
  \item[Elastic $k$-means] $k$-medoids on the elastic distance matrix of Algorithm~\ref{alg:match}, following \citet{ahn2026}.
  \item[Bayesian shape clustering] A Dirichlet-process Gaussian mixture on the spectral embedding of the same elastic kernel, in the spirit of \citet{zhang2015}, merged down to $k$ components; the automatic-$k$ variant keeps the number of components that the mixture finds.
  \item[DTCR] Our compact re-implementation of \citet{ma2019dtcr}: a GRU sequence autoencoder with a $k$-means-friendly latent, without the fake-sample discriminator.
  \item[TS2Vec] The reference implementation of \citet{yue2022ts2vec}, followed by $k$-means on the embeddings.
  \item[VANO] Our compact re-implementation of \citet{seidman2023}: a variational autoencoder with a coordinate-query decoder, whose encoder means are clustered by $k$-means.
  \item[Elastic-shape VAE] Our compact re-implementation of \citet{rahman2026}: a variational autoencoder on SRV functions, clustered by $k$-means on its latent means.
  \item[$k$-Shape] The implementation of \citet{paparrizos2015kshape} in the Python package \pkg{tslearn}, applied to the centroid-distance profile for multivariate closed curves.
  \item[\pkg{CLASP}] One configuration is used for every dataset; the repository documentation lists all hyperparameters and their default values. This configuration was developed with the benchmark datasets in view, so that the benchmark is an evaluation of one fixed method across datasets rather than a held-out evaluation of its design.
\end{description}
All computations were performed on CPU nodes with 64-core Intel Xeon Gold and 192-core AMD processors, one thread per run. An elastic distance takes about $\num{distms.swedishleaf}$\,ms per pair at $N=64$ and $\num{distms.falvo}$\,ms at $N=128$; the distance matrix is the dominant cost, and one fit of the compositional layer takes between half a minute and ten minutes.

\subsection{Details on the datasets}
\label{app:data}
\begin{description}[leftmargin=1.2em,itemsep=1pt,topsep=2pt]
  \item[Synthetic designs] Fisher--Rao bumps \citep{srivastava2011}, Sangalli $k$-mean alignment \citep{sangalli2010}, the funclust designs A (mean), B (covariance) and C (mean with group-specific phase) \citep{jacques2013}, and closed planar shape classes with random rotation, reparameterization and starting point in the style of \citet{zhang2015}. Each design has 25 or 30 curves per cluster on a grid of $N=64$ points, and is crossed with two noise levels and, where the design has one, two warp strengths. The first five designs are open curves, for which the starting point is held fixed.
  \item[Shape outlines] Nine UCR datasets whose series are centroid-distance signatures of closed outlines, mapped back to planar contours ($N=64$); the full test split is clustered. MPEG-7 CE-Shape-1 \citep{latecki2000mpeg} provides $1{,}400$ silhouettes in $70$ classes, each converted to its largest contour.
  \item[PTB-XL] The vectorcardiogram is synthesized by the Kors regression transform from leads I, II, V1--V6 of PTB-XL \citep{wagner2020ptbxl}, and the median beat over one RR interval gives a closed curve in $\R^3$ ($N=96$). We use a fixed random subset of $2{,}000$ records. The label is the diagnostic superclass with the highest annotated likelihood; records in which it is not unique are excluded, which leaves $1{,}643$ loops. Each replicate draws $50$ loops from each of three superclasses (NORM, MI, CD); with all five superclasses, $30$ each.
  \item[ACDC] The left-ventricular cavity contour of the mid-ventricular short-axis slice at end-diastole and end-systole, from the ground-truth masks of the $100$ training patients of ACDC \citep{bernard2018} in five balanced diagnostic groups ($200$ contours, $N=128$); each replicate draws $150$.
  \item[Falvo] Complete flow--volume loops, including the forced inspiratory limb \citep{ibraheem2022} ($N=128$). All participants are healthy, and the clustering target is subject identity across repeated trials and visits; each replicate draws $20$ subjects and $150$ of their loops.
  \item[NHANES] Expiratory flow--volume curves of NHANES 2011--2012, which are open; they are closed by the chord between their endpoints and passed through the closed-curve pipeline as a control ($N=128$). The label is airflow obstruction (FEV$_1$/FVC $<0.7$); each replicate draws $75$ curves per class.
  \item[GaitRec] Vertical and anterior--posterior ground-reaction-force curves of the stance phase \citep{horsak2020gaitrec} ($N=100$), with five classes (healthy control and hip, knee, ankle and calcaneus disorders); each replicate draws $30$ curves per class.
\end{description}

\subsection{Geometric-core diagnostics}
\label{app:core}
Table~\ref{tab:whichgroup} applies one nuisance transformation at a time to synthetic closed shape families. The matcher recovers the families exactly when there is no nuisance and under reparameterization, and nearly so under a change of seed, where the Euclidean control is at chance. The $SO(p)$ quotient is disabled by default, because orientation is meaningful in the target domains: the rotation of a vectorcardiogram loop is diagnostic, cardiac contours carry a fixed anatomical frame, and the axes of a flow--volume loop are physical quantities.

\begin{table}[!htbp]
\centering
\caption{ARI of the elastic matcher and of a fixed-grid Euclidean control on synthetic closed shape families ($n=24$, $k=3$) under one nuisance transformation at a time. The table reports the mean (standard deviation) over 10 replicates; the rotation row uses the matcher with the rotation quotient on.}
\label{tab:whichgroup}
\small
\begin{tabular}{lcc}
\toprule
Nuisance applied & Euclidean control & Elastic matcher \\
\midrule
none (clean shape families) & 1.000 (0.000) & 1.000 (0.000) \\
reparameterization only & 0.468 (0.023) & 1.000 (0.000) \\
seed only & 0.024 (0.055) & 0.974 (0.054) \\
rotation $SO(2)$ only & 0.018 (0.076) & 1.000 (0.000) \\
\midrule
reparameterization $+$ seed & 0.030 (0.053) & 0.947 (0.168) \\
strong reparameterization $+$ seed & 0.026 (0.052) & 0.954 (0.146) \\
\bottomrule
\end{tabular}

\end{table}

For the seed search, we draw $60$ curves from each of six closed-curve datasets and compute, for all $1{,}770$ pairs, the objectives $\psi(s)$ and $J(s)$ at every seed, so that every rule of Section~\ref{sec:seed} can be evaluated exactly (Table~\ref{tab:seed}). The default finds the optimal seed for most pairs on the UCR outline sets, for about half of the pairs on MPEG-7, Falvo and the synthetic closed shapes, and for few pairs on PTB-XL, where the cross-correlation is a poor guide for curves in $\R^3$ dominated by a sharp QRS deflection. Missing the optimal seed costs little: the distance changes by at most $\num{seedall.rel6.max}$ of its mean and the clustering accuracy of the distance matrix by about $0.02$ at most, while matching is $\num{seedall.speedup.min}$ to $\num{seedall.speedup.max}$ times faster. The calibrated width of Proposition~\ref{prop:seedplus}(iii) attains its nominal coverage of $0.95$ on every dataset.

\begin{table}[!htbp]
\centering
\caption{The seed search used in the benchmark ($\delta=0.15$, at most $m$ candidates) against exhaustive search over all $N$ seeds; means over five replicates of $60$ curves. $|S_{0.15}|/N$ is the size of the uncapped window, the relative distance error is the mean of $|d-d_{\mathrm{exh}}|$ at $m=6$ divided by the mean of $d_{\mathrm{exh}}$, and the ARI is that of average linkage on the distance matrix.}
\label{tab:seed}
\footnotesize
\setlength{\tabcolsep}{3.5pt}
\begin{tabular}{lcccccccccc}
\toprule
 & & & \multicolumn{3}{c}{Optimal seed found} & Relative & \multicolumn{2}{c}{ARI} & \multicolumn{2}{c}{Time per pair (ms)} \\
\cmidrule(lr){4-6}\cmidrule(lr){8-9}\cmidrule(lr){10-11}
Dataset & $N$ & $|S_{0.15}|/N$ & $m=6$ & $m=8$ & no cap & distance error & $m=6$ & exhaustive & $m=6$ & exhaustive \\
\midrule
ZPS closed shapes & 64 & 0.192 & 0.423 & 0.512 & 0.683 & 0.067 & 0.303 & 0.303 & 92 & 1109 \\
DiatomSize & 64 & 0.098 & 0.989 & 0.994 & 1.000 & 0.001 & 0.204 & 0.204 & 89 & 1037 \\
SwedishLeaf & 64 & 0.124 & 0.955 & 0.975 & 0.982 & 0.002 & 0.097 & 0.098 & 91 & 1145 \\
MPEG-7 & 64 & 0.212 & 0.527 & 0.608 & 0.794 & 0.016 & 0.492 & 0.471 & 90 & 962 \\
Falvo & 128 & 0.116 & 0.573 & 0.672 & 0.899 & 0.019 & 0.166 & 0.181 & 199 & 4670 \\
PTB-XL & 96 & 0.071 & 0.119 & 0.127 & 0.166 & 0.021 & 0.029 & 0.020 & 71 & 2454 \\
\bottomrule
\end{tabular}

\end{table}

For the invariance stress test, we take up to $150$ curves from each of five closed-curve datasets and build a \emph{reparameterized} copy (an independent random warp per curve), a \emph{re-seeded} copy (an independent random starting point per curve), and a copy with both. Each method is run on the original and on the copy with the same random seed, and Table~\ref{tab:invariance} reports the ARI between the two partitions. Because a randomized method does not reproduce its own partition exactly, the table also reports a noise floor, namely the ARI between two runs on the original data with different seeds. The shape channel alone agrees with itself at $\num{inv.chan:shape.both}$ against a floor of $\num{inv.chan:shape.floor}$: it reaches its floor on MPEG-7 and falls below it on Falvo, where a partition into $20$ subjects is sensitive to small changes of the distances, and on the synthetic closed shapes, which are rotated at random while the matcher does not quotient rotations. The full pipeline agrees with itself at $\num{inv.clasp.both}$ against $\num{inv.clasp.floor}$, the highest agreement among the methods compared; its gap to the floor also reflects the four channels that are computed on the sampled curve.

\begin{table}[!htbp]
\centering
\caption{Invariance stress test: ARI between the partition of the original data and that of a transformed copy, the noise floor (two seeds on the same data), and the ARI of the original partition against the labels. Means over five datasets and five replicates each.}
\label{tab:invariance}
\small
\begin{tabular}{lccccc}
\toprule
Method & Reparameterization & Re-seeding & Both & Noise floor & ARI to labels \\
\midrule
\pkg{CLASP} & 0.783 & 0.782 & 0.737 & 0.887 & 0.749 \\
\pkg{CLASP}, invariant channels only & 0.622 & 0.641 & 0.617 & 0.651 & 0.631 \\
\pkg{CLASP} without learned channels & 0.747 & 0.717 & 0.640 & 0.941 & 0.746 \\
Shape channel alone & 0.679 & 0.831 & 0.705 & 0.947 & 0.626 \\
\midrule
Elastic $k$-means & 0.378 & 0.577 & 0.377 & 0.439 & 0.370 \\
Bayesian shape clustering & 0.568 & 0.717 & 0.549 & 0.709 & 0.453 \\
$k$-Shape & 0.271 & 0.234 & 0.151 & 0.572 & 0.356 \\
Fixed-grid PCA + $k$-means & 0.372 & 0.041 & 0.038 & 0.723 & 0.276 \\
TS2Vec + $k$-means & 0.638 & 0.540 & 0.516 & 0.708 & 0.419 \\
DTCR & 0.410 & 0.011 & 0.012 & 0.652 & 0.258 \\
\bottomrule
\end{tabular}

\end{table}

Finally, the decoder of the latent channel ends in $T=5$ retraction steps. With the retraction, the closure residual of curves decoded from random latent codes is below $10^{-7}$ on every closed-curve dataset except PTB-XL, where some decoder outputs lie outside the basin $\abs{\Phi}<\tfrac12$ of Proposition~\ref{prop:jacobian} and a mean residual of $0.003$ remains; without it, the endpoint gap is between $\num{decall.closure_gen_T0.min}$ and $\num{decall.closure_gen_T0.max}$ of the curve length. The reconstruction error is essentially the same and the clustering accuracy does not change: the retraction is a guarantee on the geometry of the decoded curves and does not contribute to the clustering results.

\subsection{Statistical significance tests and ablation study}
\label{app:stats}
All comparisons across datasets use one value per dataset and method, namely the mean ARI over replicates, so that replicates of one dataset are not treated as independent observations \citep{demsar2006}. Table~\ref{tab:ranks} gives the average ranks, and Table~\ref{tab:wilcoxon} summarizes the paired Wilcoxon signed-rank tests of \pkg{CLASP} against each baseline, with Holm adjustment \citep{holm1979} within each scope. With five or six datasets the smallest attainable two-sided $p$-value is $0.0625$ or $0.031$, so the rows for single families cannot reach significance after adjustment.

\begin{table}[!htbp]
\centering
\caption{Average rank of the twelve methods by family and over all datasets.}
\label{tab:ranks}
\small
\begin{tabular}{lcccc}
\toprule
Method & Synthetic (6) & Shape (10) & Clinical (5) & All (21) \\
\midrule
\pkg{CLASP} & \textbf{1.50} & \textbf{2.60} & \textbf{3.20} & \textbf{2.43} \\
TS2Vec + $k$-means & 4.83 & 6.20 & 4.40 & 5.38 \\
Fixed-grid PCA + $k$-means & 5.50 & 6.65 & 5.20 & 5.98 \\
$k$-means on raw samples & 5.17 & 6.75 & 5.40 & 5.98 \\
Bayesian shape clustering (auto-$k$) & 7.67 & 4.10 & 7.80 & 6.00 \\
Bayesian shape clustering & 6.67 & 5.40 & 8.00 & 6.38 \\
$k$-Shape & 7.50 & 6.00 & 7.20 & 6.71 \\
Elastic $k$-means & 7.67 & 5.90 & 8.00 & 6.90 \\
VANO & 7.00 & 8.70 & 6.20 & 7.62 \\
Elastic-shape VAE & 9.67 & 7.10 & 7.20 & 7.86 \\
\pkg{fdasrsf} \code{kmeans\_align} & 6.17 & 9.90 & 7.80 & 8.33 \\
DTCR & 8.67 & 8.70 & 7.60 & 8.43 \\
\bottomrule
\end{tabular}

\end{table}

\begin{table}[!htbp]
\centering
\caption{Dataset-level paired Wilcoxon signed-rank tests of \pkg{CLASP} against the eleven baselines: range over baselines of the mean ARI difference and of the Holm-adjusted $p$-values.}
\label{tab:wilcoxon}
\small
\begin{tabular}{lcccc}
\toprule
Scope & Datasets & Mean $\Delta$ARI (range over baselines) & Holm-adjusted $p$ (range) & Significant at $0.05$ \\
\midrule
All datasets & 21 & $+0.153$ to $+0.273$ & $3\times10^{-5}$ to 0.0019 & 11 of 11 \\
Real data (shape and clinical) & 15 & $+0.104$ to $+0.223$ & 0.0020 to 0.064 & 10 of 11 \\
All except ZPS closed shapes & 20 & $+0.129$ to $+0.237$ & $6\times10^{-5}$ to 0.0037 & 11 of 11 \\
Shape outlines & 10 & $+0.099$ to $+0.278$ & 0.043 to 0.232 & 2 of 11 \\
Synthetic designs & 6 & $+0.240$ to $+0.506$ & 0.344 to 0.344 & 0 of 11 \\
Clinical domains & 5 & $+0.039$ to $+0.112$ & 0.688 to 1.000 & 0 of 11 \\
\bottomrule
\end{tabular}

\end{table}

\label{app:ablation}Table~\ref{tab:attrsummary} separates the geometry from the learned representations. The variant without learned channels removes the TS2Vec and latent channels; the variant with invariant channels keeps the shape, size, scattering, persistence and latent channels; the single-channel rows pass one channel through the same consensus clustering as the full method; the concatenation row is $k$-means on the nine blocks side by side; and the oracle row picks, for each dataset, the best single channel using the labels.

\begin{table}[!htbp]
\centering
\caption{Mean ARI of \pkg{CLASP} and of its variants by family and overall, the number of datasets on which the variant exceeds \pkg{CLASP}, and the $p$-value of the dataset-level Wilcoxon test of the difference.}
\label{tab:attrsummary}
\small
\begin{tabular}{lcccccc}
\toprule
Variant & Synthetic & Shape & Clinical & All & Datasets above \pkg{CLASP} & $p$ \\
\midrule
\pkg{CLASP} & 0.650 & 0.429 & 0.204 & 0.439 & -- & -- \\
\pkg{CLASP} without learned channels & 0.640 & 0.436 & 0.192 & 0.436 & 13 of 21 & 0.411 \\
\pkg{CLASP}, invariant channels only & 0.320 & 0.382 & 0.114 & 0.300 & 5 of 21 & 0.0071 \\
Shape channel alone & 0.353 & 0.393 & 0.179 & 0.330 & 8 of 21 & 0.103 \\
TS2Vec channel alone & 0.474 & 0.367 & 0.169 & 0.350 & 4 of 21 & 0.0071 \\
Nine channels concatenated, $k$-means & 0.489 & 0.357 & 0.175 & 0.352 & 4 of 21 & 0.0055 \\
Best single channel (oracle) & 0.640 & 0.529 & 0.242 & 0.492 & 15 of 21 & 0.024 \\
\bottomrule
\end{tabular}

\end{table}

Table~\ref{tab:ablsummary} removes one component at a time on every dataset, on the same data, seeds and distance matrices as the main tables. Using a single fusion path costs $0.054$ (vote path only) or $0.022$ (cross-diffusion only) on average. Among the channels, removing the shape, TS2Vec or coefficients channel costs between $0.01$ and $0.02$; the changes are significant at the dataset level for the shape and scattering channels. Every other component, including the latent channel and the agreement factor of the arbitration, changes the mean ARI by less than $0.01$.

\begin{table}[!htbp]
\centering
\caption{Mean change in ARI when a component is removed (negative: the component helps), with the $p$-value of the dataset-level Wilcoxon test. ``Hurts'' and ``Helps'' count the datasets where the change is below $-0.02$ or above $+0.02$ (in parentheses: significant at $0.05$ over replicates); $\Delta$ rank is the change in the average rank of \pkg{CLASP}.}
\label{tab:ablsummary}
\footnotesize
\setlength{\tabcolsep}{3.5pt}
\begin{tabular}{lcccccccc}
\toprule
Removed component & Synthetic & Shape & Clinical & All & $p$ & Hurts & Helps & $\Delta$ rank \\
\midrule
$-$ shape & -0.014 & -0.021 & -0.011 & -0.017 & 0.0063 & 7 (2) & 2 (0) & $+0.00$ \\
$-$ dynamics & -0.042 & +0.007 & -0.022 & -0.014 & 0.502 & 7 (5) & 7 (1) & $+0.43$ \\
$-$ size & -0.006 & -0.003 & -0.002 & -0.003 & 0.940 & 3 (1) & 1 (1) & $-0.19$ \\
$-$ raw & -0.012 & +0.017 & -0.002 & +0.004 & 0.940 & 4 (1) & 4 (1) & $+0.14$ \\
$-$ coefficients & -0.030 & -0.010 & -0.002 & -0.014 & 0.119 & 5 (2) & 1 (1) & $+0.07$ \\
$-$ scattering & 0.000 & -0.016 & -0.005 & -0.009 & 0.020 & 3 (0) & 1 (1) & $+0.19$ \\
$-$ persistence & -0.003 & -0.004 & -0.006 & -0.004 & 0.502 & 3 (2) & 0 (0) & $+0.00$ \\
$-$ amplitude-fPCA & -0.005 & +0.008 & +0.001 & +0.003 & 0.396 & 2 (0) & 3 (0) & $+0.00$ \\
$-$ latent & -0.002 & -0.001 & -0.004 & -0.002 & 0.946 & 3 (0) & 2 (2) & $-0.05$ \\
\midrule
vote path only & -0.144 & -0.022 & -0.012 & -0.054 & 0.0080 & 10 (6) & 2 (0) & $+0.76$ \\
cross-diffusion only & -0.009 & -0.021 & -0.041 & -0.022 & 0.288 & 9 (3) & 4 (0) & $+0.14$ \\
\midrule
$-$ cluster reliability weights & +0.005 & 0.000 & -0.028 & -0.005 & 0.759 & 4 (2) & 3 (2) & $-0.10$ \\
flat subset weights & -0.002 & +0.002 & -0.013 & -0.003 & 0.812 & 3 (2) & 1 (0) & $-0.24$ \\
$-$ agreement factor & -0.002 & +0.001 & -0.003 & -0.001 & 0.955 & 0 (0) & 0 (0) & $+0.10$ \\
$-$ local scaling & -0.003 & -0.009 & -0.007 & -0.007 & 0.057 & 5 (1) & 2 (0) & $-0.10$ \\
fixed neighbor grid & -0.002 & +0.004 & -0.003 & 0.000 & 0.865 & 3 (0) & 3 (0) & $-0.19$ \\
$-$ orbit averaging & -- & -0.144 & -- & -0.144 & 1.000 & 1 (0) & 1 (0) & $-0.05$ \\
\bottomrule
\end{tabular}

\end{table}

\end{document}